\documentclass[preprint,hidelinks,onefignum,onetabnum]{siamart251216}

\usepackage{lipsum}
\usepackage{amsfonts}
\usepackage{graphicx}
\usepackage{epstopdf}
\usepackage{algorithmic}
\usepackage{subfig}
\ifpdf
  \DeclareGraphicsExtensions{.eps,.pdf,.png,.jpg}
\else
  \DeclareGraphicsExtensions{.eps}
\fi

\newsiamremark{remark}{Remark}
\newsiamremark{hypothesis}{Hypothesis}
\crefname{hypothesis}{Hypothesis}{Hypotheses}
\newsiamthm{claim}{Claim}
\newsiamremark{fact}{Fact}
\crefname{fact}{Fact}{Facts}

\title{Born-FTT: Quantum-Inspired Density Estimation via Neural Functional Tensor Trains
}

\author{Yani Feng\thanks{The University of Hong Kong Shenzhen Institute of Research and Innovation
  (\email{fengyn2019@gmail.com}).}
}

\usepackage{amsopn}

\ifpdf
\hypersetup{
  pdftitle={Born-FTT: Quantum-Inspired Density Estimation via Neural Functional Tensor Trains},
  pdfauthor={D. Doe, P. T. Frank, and J. E. Smith}
}
\fi

\begin{document}

\maketitle

\begin{abstract}
Generative modeling aims to learn high-dimensional probability distributions. Tensor train (TT) representations provide an efficient low-rank framework for modeling such distributions. Building on the probabilistic interpretation of quantum states, discrete TT-based generative models have been developed for high-dimensional discrete distributions,
 while their extension to continuous distributions remains less explored. 
We propose Born-FTT, a continuous quantum-inspired density estimation framework that represents a wavefunction as a neural functional tensor train (FTT), 
whose TT-core functions are parameterized by neural networks. The density is obtained by Born’s rule: squaring the FTT representation and dividing by a normalization factor. 
This guarantees nonnegativity, tractable normalization, direct sampling and calculations of marginal distributions. 
We establish a Jensen–Shannon divergence bound that explicitly captures the dependence on the FTT rank, dimension, and smoothness through its TT-truncation term, along with an arbitrarily small network-approximation term.
Experiments on density estimation, real-world data, PDEs, 
and statistical mechanics show that Born-FTT achieves competitive performance compared against related generative models.
\end{abstract}



\section{Introduction}
Density estimation is a fundamental problem in statistics, machine learning, and computational physics. Given samples from an unknown distribution $p(\mathbf{x})$, the goal is to learn a tractable approximation $p_{\theta}(\mathbf{x})\approx p(\mathbf{x})$.
 A closely related problem arises in computational physics, where the density is implicitly defined as the solution of a known PDE, such as the Fokker–Planck equation, and the goal is to learn a tractable representation of that solution.
Classical nonparametric estimators such as kernel density estimation \cite{scott1977kernel} and histograms \cite{scott1979optimal} suffer from the curse of dimensionality. 
This has motivated a wide range of parametric and neural approaches.

Deep generative models have become the dominant paradigm for high-dimensional density estimation. 
Variational autoencoders (VAEs) \cite{kingma2013auto} optimize a tractable evidence lower bound, but the bound is often loose and generated samples are often blurry. 
Generative adversarial networks (GANs) \cite{goodfellow2020generative} generate visually sharp and realistic samples, yet they lack tractable likelihoods and suffer from unstable training. 
Normalizing flows \cite{Dinh_2014,dinh2016density} give tractable likelihoods and invertible sampling, 
yet their architectural constraints—such as invertibility and tractable Jacobians—limit expressiveness. 
More recently, diffusion models \cite{ho2020denoising,song2021denoising} achieve state-of-the-art sample quality, but their sampling requires hundreds to thousands of network evaluations, and likelihood evaluation remains expensive. Across these models, there is a common trade-off among tractable likelihood, efficient sampling, training stability, and architectural expressiveness.

Tensor networks offer a complementary approach. By representing a high-dimensional array as a product of low-order cores, tensor train (TT) decomposition breaks the curse of dimensionality \cite{oseledets2011tensor} and provides a low-rank representation of high-dimensional probability distributions.
Despite significant progress in tensor train density estimation \cite{dolgov2020approximation,novikov2021tensor,han2018unsupervised}, much of the existing literature rests on three limitations:
\begin{itemize}
    \item \textbf{limitation 1.} Quantum-inspired generative models have been limited to discrete or binary random variables and cannot natively represent continuous high-dimensional distributions.
     \item \textbf{limitation 2.} Continuous TT density estimations have employed prefixed basis functions (e.g., polynomials or Fourier modes), lacking the ability to adaptively learn nonlinear univariate functions directly from data.
     \item \textbf{limitation 3.} Within this line of work, it has been viewed as challenging to simultaneously satisfy three desirable properties: provable error bounds, tractable normalization, and nonnegativity. Existing methods achieve at most two of these three properties.
\end{itemize}
Inspired by a probabilistic interpretation of quantum physics, Han et al. \cite{han2018unsupervised} model the probability distribution as the normalized squared magnitude of a wavefunction $\psi(\mathbf{x})$, with the wavefunction parameterized by a discrete tensor train decomposition.
This construction is inherently constrained by \textbf{limitation 1}: it operates exclusively over binary or categorical spaces and requires discretization to handle continuous domains.
Dolgov et al. \cite{dolgov2020approximation} propose an interpolated tensor train approximation $p_{\theta}(\mathbf{x})$ based on a small number of evaluations of the target density $p(\mathbf{x})$. 
However, this formulation does not guarantee nonnegative density estimates, violating a core probabilistic requirement and failing to satisfy the combined properties in \textbf{limitation 3}.
Novikov et al. \cite{novikov2021tensor} constructs a tensor train approximation to the coefficients' matrix for the expansion of the approximate wavefunction $\psi_{\theta}(\mathbf{x})$:
\begin{align*}
    \psi_{\theta}(\mathbf{x})&=\sum_{i_1=1,...,i_d=1}^{m,...,m}\alpha_{\theta}^{i_1,\dots,i_d}f_{i_1}(x_1)\cdots f_{i_d}(x_d)\\
    &\approx \sum_{i_1=1,...,i_d=1}^{m,...,m} G_1(i_1)
    \cdots G_d(i_d)f_{i_1}(x_1)\cdots f_{i_d}(x_d),
\end{align*}
where $\{f_{i_1},\dots,f_{i_d}\}_{i_1=1,\dots,i_d=1}^{m,\dots,m}$ are prescribed one-dimensional basis functions. 
This approach is subject to \textbf{limitation 2}, as it relies on fixed predefined basis functions.
Furthermore, it lacks provable approximation error bounds.

To overcome these limitations, we propose Born-FTT, a continuous quantum-inspired density
estimation framework.
Born-FTT represents the wavefunction $\psi_{\theta}(\mathbf{x})$ in an FTT format whose cores are parameterized by neural networks, and defines the density via Born’s rule $p_{\theta}(\mathbf{x}) = |\psi_{\theta}(\mathbf{x})|^2/Z_{\theta}$.
This construction natively handles continuous variables, learns adaptive univariate features, and provides nonnegativity, tractable normalization, direct sampling, calculations of marginal distributions and provable approximation guarantees. 
Table \ref{tab1:comparison} compares Born-FTT with representative generative models and tensor train methods.

The main contributions of this work are summarized as follows.
\begin{itemize}
\item \textbf{Continuous quantum-inspired density estimation framework.} 
We introduce Born-FTT, a continuous quantum-inspired density estimation framework based on neural functional tensor trains. 
It extends discrete TT generative models from discrete to continuous domains, and parameterizes FTT cores by trainable neural networks
, enabling flexible approximation of high-dimensional continuous distributions.
\item \textbf{Provable approximation guarantees.} 
We prove a Jensen–Shannon divergence bound in which the FTT-truncation term depends on the FTT rank, dimension, and smoothness, with an additional arbitrarily small network-approximation term.
\item \textbf{Broad empirical validation.} 
We demonstrate Born-FTT on synthetic density estimation, real-world datasets (POWER and GAS), PDE solving (a 4D Neumann problem and an 8D Fokker--Planck equation), and statistical mechanics (the 2D XY model). 
Born-FTT achieves performance comparable to that of related generative models, showing its effectiveness across diverse high-dimensional problems.
\end{itemize}

The paper is structured as follows. 
In Section \ref{FTTDE_sec}, we introduce Born-FTT, a continuous quantum-inspired density estimation framework. 
In Section \ref{theoretical_sec}, we provide theoretical analysis of the approximation property of Born-FTT.
In Section \ref{experiments_sec}, we present numerical experiments to demonstrate the performance of Born-FTT. Finally, we conclude in Section \ref{conclu_sec}.
\begin{table}[htbp]
\setlength{\tabcolsep}{3pt}
 \caption{Comparison of representative generative and tensor train density estimation methods.
  Cont.: continuous domain; Nonneg.: nonnegativity; Norm.: tractable normalization; Samp.: direct sampling; 
  Marginal.: computations of marginal distributions; Adapt.: adaptive basis/neural parameterization.}
 \label{tab1:comparison}
\begin{center}
  \begin{tabular}{lcccccc} \hline
Method & Cont. & Nonneg. & Norm. & Samp. & Marginal. & Adapt.\\ \hline
Han et al. \cite{han2018unsupervised} & No & Yes & Yes & Yes & Yes & No \\
Dolgov et al. \cite{dolgov2020approximation} & Yes & No & No & Yes & Yes & No \\ 
Squared TTDE \cite{novikov2021tensor} & Yes & Yes & Yes & Yes & Yes & No \\ 
RealNVP/Glow \cite{dinh2016density,kingma2018glow} & Yes & Yes & Yes & Yes & No & Yes \\ 
Diffusion model \cite{ho2020denoising,song2021denoising} & Yes & Yes & No & No & No & Yes \\ 
\textbf{Born-FTT (ours)} & \textbf{Yes} & \textbf{Yes} & \textbf{Yes} & \textbf{Yes} & \textbf{Yes} & \textbf{Yes} \\ \hline
  \end{tabular}
\end{center}
\end{table}

\section{Method}\label{FTTDE_sec}
Given samples $\{\mathbf{x}^{(i)}\}_{i=1}^N$ from an unknown probability distribution, 
generative modeling aims to learn the distribution from the samples and then draw new samples from the learned distribution.
Before diving into the details of our proposed method, we first review a discrete quantum-inspired generative model \cite{han2018unsupervised}.
\subsection{Discrete Quantum-Inspired generative model}
Generative modeling and quantum physics both tackle probability distributions. In quantum mechanics, a probability distribution is not modeled directly; instead, one models a complex wavefunction $\psi(\mathbf{x})$, and the probability distribution is given by the squared norm of the wavefunction via Born’s rule.
Inspired by this formulation, the discrete quantum-inspired generative model \cite{han2018unsupervised} restrict the wavefunction to be real-valued and represents probabilities by 
\begin{align*}
P(\mathbf{x})=\frac{|\psi(\mathbf{x})|^2}{Z},
\end{align*}
where $\mathbf{x} \in \{0,1\}^{d}$ is a $d$-dimensional binary random vector and $Z=\sum_{x}|\psi(\mathbf{x})|^2$ is the normalization factor.
Hence, $P(\mathbf{x})$ is automatically non-negative and naturally admits a quantum mechanical interpretation: each generated sample can be read as the outcome of measuring a quantum state.

Since computing $Z$ suffers from the curse of dimensionality, discrete tensor train decomposition is introduced to represent the wavefunction, i.e.,
\begin{align*}
    \psi(\mathbf{x})&=\psi(x_1,x_2,\dots,x_d)\\
    &=\sum_{\alpha_0=1}^{r_0}\sum_{\alpha_1=1}^{r_1}\cdots\sum_{\alpha_d=1}^{r_d} \mathrm{G_1}(\alpha_0,i_1,\alpha_1)\mathrm{G_2}(\alpha_1,i_2,\alpha_2)\cdots \mathrm{G_d}(\alpha_{d-1},i_d,\alpha_d)\\
&=G_1(x_1)G_2(x_2)\cdots G_d(x_d),\ \mathbf{x} \in \{0,1\}^{ d}, 
\end{align*}
where  $G_k\in \mathbb{R}^{r_{k-1}\times 2\times r_k}$ are called TT-cores, $G_k(x_k)\in \mathbb{R}^{r_{k-1}\times r_k}$ is a slice of $G_k$, for $k=1,2,\ldots,d$, and $\mathbf{r}=(r_0,r_1,\ldots,r_d)$ are called TT ranks with $r_0 = r_d = 1$.
Owing to this TT format, the computational complexity of evaluating $Z$ is reduced to $\mathcal{O}(dr^3)$, where $r=\max_{k} r_k$. 
$\psi$ contains $O(dr^2)$ parameters, which are learned by minimizing the following negative log-likelihood function:
\begin{align*}
    \mathcal{L}(G_1,\dots,G_d)=-\frac{1}{N}\sum_{i=1}^{N}\log P(\mathbf{x}^{(i)})=-\frac{1}{N}\sum_{i=1}^{N}\log |\psi(\mathbf{x}^{(i)})|^2+\log Z.
\end{align*}
\subsection{Continuous quantum-inspired density estimation}
The discrete quantum-inspired generative model relies on discrete tensor train decomposition and is therefore inherently limited to discrete probability distributions. We thus generalize the discrete method to the continuous setting and refer to the resulting continuous quantum-inspired density estimation method as Born-FTT.

We first introduce a continuous/functional tensor train decomposition to replace the discrete tensor train decomposition. 
Let  $\psi :\Omega \subset \mathbb{R}^d  \to \mathbb{R}$ be a tensor function.
For any $\mathbf{x} \in \Omega$, $\psi(\mathbf{x})$ is represented in the FTT format as
\begin{align}\label{hx}
\psi(\mathbf{x})&=\psi(x_1,\dots,x_d) \nonumber\\
&=\sum_{\alpha_0=1}^{r_0}\sum_{\alpha_1=1}^{r_1}\cdots\sum_{\alpha_d=1}^{r_d} \psi_1^{(\alpha_0,\alpha_1)}(x_1)\psi_2^{(\alpha_1,\alpha_2)}(x_2)\cdots \psi_d^{(\alpha_{d-1},\alpha_d)}(x_d).
\end{align}
where $\psi_i(\cdot): \Omega_i \to \mathbb{R}^{r_{i-1}\times r_{i}},i=1,\dots,d$ are called TT core functions, and $\mathbf{r}=(r_0,r_1,\ldots,r_d)$ are called FTT-ranks with $r_0 = r_d = 1$.
This FTT decomposition naturally extends the discrete tensor train decomposition from discrete grids to the continuous domain \cite{oseledets2013constructive,bigoni2016spectral}. 
Note that adjacent TT-core functions are linked by a shared index, which serves as the bond index of the FTT decomposition and couples neighboring cores.

To endow $\psi(\mathbf{x})$ with strong nonlinear expressive capacity while enabling it to adapt to different distributions, we parameterize each TT core function using a neural network.
The resulting approximate density $p_{\theta}(\mathbf{x})$ is then represented as:
\begin{align*}
    p_{\theta}(\mathbf{x})=\frac{|\psi_{\theta}(\mathbf{x})|^2}{Z_{\theta}},
\end{align*}
where $Z_{\theta}=\int |\psi_{\theta}(\mathbf{x})|^2 dx$ and $\psi_{\theta}(\mathbf{x})$  is parameterized by functional tensor train neural networks (FTTNN):
\begin{align}\label{FTNN}
    \psi_{\theta}(\mathbf{x})&= \psi(x_1,\dots,x_d;\theta) \nonumber\\
&=\sum_{\alpha_0=1}^{r_0}\sum_{\alpha_1=1}^{r_1}\cdots\sum_{\alpha_d=1}^{r_d} \psi_1^{(\alpha_0,\alpha_1)}(x_1;\theta_1)\psi_2^{(\alpha_1,\alpha_2)}(x_2;\theta_2)\cdots \psi_d^{(\alpha_{d-1},\alpha_d)}(x_d;\theta_d) \nonumber\\
&=\psi_1(x_1;\theta_1)\psi_2(x_2;\theta_2)\cdots \psi_d(x_d;\theta_d),
\end{align} 
with 
\begin{equation*}
    \psi_k(x_k;\theta_k)=\left[
    \begin{array}{ccc}
\psi_k^{(1,1)}(x_k;\theta_k)  & \cdots &\psi_k^{(1,r_k)}(x_k;\theta_k)\\
\vdots &  & \vdots\\
\psi_k^{(r_{k-1},1)}(x_k;\theta_k)&\cdots&\psi_k^{(r_{k-1},r_k)}(x_k;\theta_k)
\end{array}
    \right], \quad k=1,\dots,d.
\end{equation*}
Here $\theta=\{\theta_1,\dots,\theta_d\}$ are the total trainable parameters from $d$ different subnetworks. 

Given samples $\mathbf{x}^{(1)},\dots, \mathbf{x}^{(N)}$ from an unknown density function $p(\mathbf{x})$, we aim to fit a parametric density $p_{\theta}(\mathbf{x})$ to $p(\mathbf{x})$. $p_{\theta}(\mathbf{x})$ is obtained by minimizing the Kullback-Leibler (KL) divergence between $p(\mathbf{x})$ and $p_{\theta}(\mathbf{x})$,
\begin{align*}
   KL(p(\mathbf{x})||p_{\theta}((\mathbf{x}))
    &=\int_{\Omega} p(\mathbf{x}) \log \frac{p(\mathbf{x})}{p_{\theta}(\mathbf{x})} d\mathbf{x}\\
    &=-\mathbb{E}_{\mathbf{x}\sim p(\mathbf{x})}\log p_{\theta}(\mathbf{x})+C\\
    &=-\mathbb{E}_{\mathbf{x}\sim p(\mathbf{x})}\log |\psi_{\theta}(\mathbf{x})|^2+\log Z_{\theta}+C
\end{align*}
with $C=\int p(\mathbf{x})\log  p(\mathbf{x}) d\mathbf{x}$,
which is equivalent to minimizing the following loss function,
\begin{align}
\mathcal{L}(\theta)&=-\mathbb{E}_{\mathbf{x}\sim p(\mathbf{x})}\log |\psi_{\theta}(\mathbf{x})|^2+\log Z_{\theta} \nonumber \\
&\approx-\frac{1}{N_{train}}\sum_{i=1}^{N_{train}} \log |\psi_{\theta}(\mathbf{x}^{(i)})|^2+\log Z_{\theta},\quad \mathbf{x}^{(i)}\sim p(\mathbf{x}), \label{loss1}
\end{align}
with
\begin{align*}
    Z_{\theta}&=\int_{\Omega} |\psi_{\theta}(\mathbf{x})|^2 d\mathbf{x}\\
    &=\int_{\Omega_1} \psi_1(x_1;\theta_1)\otimes \psi_1(x_1;\theta_1) dx_1 \cdots \int_{\Omega_d} \psi_d(x_d;\theta_d)\otimes \psi_d(x_d;\theta_d) dx_d,
\end{align*}
and $\otimes$ denotes the Kronecker product.
Born-FTT training is performed as described in Algorithm \ref{alg2}.
\begin{algorithm}[!htb]
	\caption{Born-FTT training}
	\label{alg2}
    \begin{footnotesize}
	\begin{algorithmic}[1]
		\REQUIRE Dataset $\mathcal{D}=\{\mathbf{x^{(i)}}\}_{i=1}^N$, FTT-ranks, dimension $d$, batch size $n_{batch}$, maximum epoch number $N_E$, learning rate $\eta$, quadrature points $X$, quadrature weights $W$.
        \STATE Use FTT-ranks for designing $d$ subnetworks of the functional tensor train neural network.
        \STATE Divide $\mathcal{D}$ into $N_b$ mini-batches $\{\mathcal{D}_j\}_{j=1}^{N_b}$ where $N_b=\frac{N}{n_{batch}}$.
        \STATE Initialize parameters $\theta=(\theta_1,\dots,\theta_d)$ of the $d$ subnetworks.
        \FOR {$n = 1:N_E$}
		\FOR {$j=1:N_b$}
         \STATE Compute $Z_{\theta}=\int (\psi_1\otimes \psi_1) dx_1 \cdots \int (\psi_d\otimes \psi_d) dx_d$ using  $X$ and  $W$.
         \STATE Compute the loss function $\mathcal{L}(\theta)=-\frac{1}{n_{batch}}\sum_{i=1}^{n_{batch}} \log |\psi_{\theta}(\mathbf{x}^{(i)})|^2+\log Z_{\theta}$
         \STATE Update the parameters $\theta$ using
        the Adam optimizer \cite{kingma2014adam} with learning rate $\eta$.
         \ENDFOR
         \ENDFOR
        \STATE Let $\theta^*=\theta$, where $\theta$ includes the parameters of the $d$ subnetworks at the last epoch.
		\ENSURE The approximate density  $p_{\theta^*}(\mathbf{x})=\frac{|\psi_{\theta^*}(\mathbf{x})|^2}{Z_{\theta^*}}$.
	\end{algorithmic}
\end{footnotesize}
\end{algorithm}

\subsection{Sampling}\label{sampling_sec}
The conditional distribution method breaks down the task of sampling a 
$d$-dimensional random vector into a series of $d$ univariate generation subproblems. $p(\mathbf{x})$ can be factorized into a product of conditional densities,
\begin{align*}
    p(\mathbf{x})=p(x_1,x_2,\dots,x_d)=p(x_1)p(x_2|x_1)\cdots p(x_k|x_1,\dots,x_{k-1}) \cdots p(x_d|x_1,\dots,x_{d-1})
\end{align*}
with $p(x_k|x_1,\dots,x_{k-1})=\frac{p(x_1,\dots,x_k)}{p(x_1,\dots,x_{k-1})}$. Sampling typically proceeds in two stages: a forward pass during which all marginal and conditional probabilities are computed, and a backward sampling stage where we start from $x_1$ and sequentially sample $x_2,\dots,x_d$. 

We precompute $p_{\theta}(x_1,...,x_k),\,k=1,...,d-1$,
\begin{align*}
    &p_{\theta}(x_1,...,x_k)=\int p_{\theta}(x_1,\dots,x_k,x_{k+1},\dots,x_d)dx_{k+1}\cdots dx_d\\
    &=\frac{1}{Z_{\theta}}\int |\psi_{\theta}(x_1,\dots,x_k,x_{k+1},\dots,x_d)|^2 dx_{k+1}\cdots dx_d\\
    &= \frac{1}{Z_{\theta}}\int \Big(\psi_1(x_1;\theta_1)\cdots\psi_k(x_k;\theta_k)\psi_{k+1}(x_{k+1};\theta_{k+1})\cdots \psi_d(x_d;\theta_d)\Big)^2 dx_{k+1}\cdots dx_d\\
    &= \frac{1}{Z_{\theta}} \int (\psi_1 \otimes \psi_1)\cdots (\psi_k \otimes \psi_k)(\psi_{k+1} \otimes \psi_{k+1})\cdots (\psi_d \otimes \psi_d)dx_{k+1}\cdots dx_d\\
    &=\frac{(\psi_1 \otimes \psi_1)\cdots (\psi_k \otimes \psi_k)}{Z_{\theta}}\int (\psi_{k+1} \otimes \psi_{k+1}) dx_{k+1}\cdots \int (\psi_d \otimes \psi_d) dx_d
\end{align*}
with $Z_{\theta}=\int (\psi_1\otimes \psi_1) dx_1 \cdots \int (\psi_d\otimes \psi_d) dx_d$. It can be seen that, owing to the TT representation, the high-dimensional integrals involved in evaluating $p_{\theta}(x_1,...,x_k)$ are decomposed into a sequence of one-dimensional integrals, each of which can be accurately computed using the Gauss--Legendre quadrature. Then, samples  $\mathbf{x}=(x_1,...,x_d)$ can be generated sequentially  by  drawing 
$$x_1\sim p_{\theta}(x_1),\quad x_k\sim p_{\theta}(x_k|x_1,\dots,x_{k-1}),\ k=2,\cdots d,$$
where each univariate conditional sample is generated using the inverse transform sampling method. 
Once Born-FTT is trained, the sampling process is carried out following Algorithm \ref{alg}.
\begin{algorithm}[!htb]
	\caption{Born-FTT sampling}
	\label{alg}
    \begin{footnotesize}
	\begin{algorithmic}[1]
		\REQUIRE $\psi_{\theta^*}(\mathbf{x})$, FTT-ranks, dimension $d$, quadrature points $X$, quadrature weights $W$, sample size $N$.
        \STATE Initialize $P_{d+1}=1$.
         \FOR {$k = d:-1:1$}
         \STATE Compute $P_k=\int (\psi_k \otimes \psi_k )dx_k \cdot P_{k+1}$ using  $X$ and  $W$.
         \ENDFOR
         \STATE Sample $x_1^{(i)}$ from $p_{\theta^*}(x_1)$ using the inverse transform
sampling method, $i=1,\dots,N$.
         \FOR {$i = 1:N$}
         \FOR {$k = 2:d$}
         \STATE Compute $p_{\theta^*}(x_1^{(i)},\dots,x_{k-1}^{(i)})=\frac{(\psi_1^i \otimes \psi_1^i )\cdots(\psi_{k-1}^i \otimes \psi_{k-1}^i )}{P_1}P_k$
         with $\psi_1^i:=\psi_1(x_1^{(i)};\theta_1)$, and $\psi_{k-1}^i:=\psi_{k-1}(x_{k-1}^{(i)};\theta_{k-1})$.
         \STATE
         \STATE Sample $x_{k}^{(i)}$ from $p_{\theta^*}(x_k|x_1^{(i)},\dots,x_{k-1}^{(i)})=\frac{p_{\theta^*}(x_1^{(i)},\dots,x_{k-1}^{(i)},x_k)}{p_{\theta^*}(x_1^{(i)},\dots,x_{k-1}^{(i)})}$ using the inverse transform
sampling method, with 
$$p_{\theta^*}(x_1^{(i)},\dots,x_{k-1}^{(i)},x_k)=\frac{(\psi_1^i \otimes \psi_1^i )\cdots(\psi_{k-1}^i \otimes \psi_{k-1}^i )\Big(\psi_k(x_k;\theta_k) \otimes \psi_k(x_k;\theta_k)\Big)}{P_1}P_{k+1}.$$
         \ENDFOR
         \ENDFOR
		\ENSURE $p_{\theta^*}(\mathbf{x})$-distributed samples  $\{(x_1^{(i)},\dots,x_d^{(i)})\}_{i=1}^N$.
	\end{algorithmic}
    \end{footnotesize}
\end{algorithm}

\section{Theoretical analysis}\label{theoretical_sec}
We derive the JS divergence bound for Born-FTT, explicitly separating FTT rank truncation error and neural network approximation error.
The analysis focuses on the bound with respect to the FTT rank $r$, the dimensional dependence of the approximation error, and the regularity of the function. 

\begin{lemma}
    Let $\Omega=\Omega_1\times\cdots\times\Omega_d\subset\mathbb R^d$ be closed and bounded, with each $\Omega_i\subset\mathbb R$ a closed bounded interval. Equip $\Omega$ with the product Lebesgue measure.
    Assume $g\in \mathcal{H}^k(\Omega)(k>1)$ is  a H\"older continuous function with exponent $\alpha>1/2$.
    Then for any $\delta >0$, there exist $\mathbf{r}=(1,r,\dots,r,1)$ and the corresponding functional tensor train neural network  $\psi_{\theta}(\mathbf{x})$  such that  the following approximation property satisfies,
    \begin{align*}
        \Vert g-\psi_{\theta} \Vert_{L^2(\Omega)} \leq ||g||_{\mathcal{H}^k(\Omega)}\sqrt{(d-1)}\frac{r^{-(k-1)/2}}{\sqrt{k-1}}+\delta.
    \end{align*}
\end{lemma}
\begin{proof}
According to Theorem 4.7 \cite{bigoni2016spectral}, for $\mathbf{r}=(1,r,\dots,r,1)$, there exists $g_{TT}(\mathbf{x})=\sum_{\alpha_0,\dots,\alpha_d=1}^{\mathbf{r}} h_1^{(\alpha_0,\alpha_1)}(x_1)\cdots h_d^{(\alpha_{d-1},\alpha_d)}(x_d)$, $h_i^{(\alpha_{i-1},\alpha_i)}\in L^2(\Omega_i)$
such that
\begin{align*}
     ||g-g_{TT}||_{L^2(\Omega)}\leq ||g||_{\mathcal{H}^k(\Omega)}\sqrt{(d-1)\zeta (k,r+1)},
\end{align*}
where $\zeta$ is the Hurwitz zeta function.
For $k>1$, we can use the following bound:
\begin{align*}
    \zeta (k,r+1)=\sum_{i=r+1}^{\infty} i^{-k} \leq \int_{r}^{\infty} i^{-k} di=\frac{r^{-(k-1)}}{k-1},
\end{align*}
which gives 
\begin{align*}
    ||g-g_{TT}||_{L^2(\Omega)}\leq ||g||_{\mathcal{H}^k(\Omega)}\sqrt{(d-1)}\frac{r^{-(k-1)/2}}{\sqrt{k-1}}.
\end{align*}

Since continuous functions are dense in \(L^2(\Omega_i)\), for any \(\delta_1>0\), there exists a continuous function \(c_i^{(\alpha_{i-1},\alpha_i)}\) such that
\[
\|h_i^{(\alpha_{i-1},\alpha_i)} - c_i^{(\alpha_{i-1},\alpha_i)}\|_{L^2(\Omega_i)} < \frac{\delta_1}{2}.
\]
By the universal approximation theorem \cite{hornik1991approximation,leshno1993multilayer}, there exists an FCN \(\psi_i^{(\alpha_{i-1},\alpha_i)}(x_i;\theta_i)\) such that
\[
\|c_i^{(\alpha_{i-1},\alpha_i)} - \psi_i^{(\alpha_{i-1},\alpha_i)}\|_{L^2(\Omega_i)} < \frac{\delta_1}{2}.
\]
Therefore,
\begin{align*}
   &\|h_i^{(\alpha_{i-1},\alpha_i)} - \psi_i^{(\alpha_{i-1},\alpha_i)}\|_{L^2(\Omega_i)}\\
&\le \|h_i^{(\alpha_{i-1},\alpha_i)} - c_i^{(\alpha_{i-1},\alpha_i)}\|_{L^2(\Omega_i)}
+ \|c_i^{(\alpha_{i-1},\alpha_i)} - \psi_i^{(\alpha_{i-1},\alpha_i)}\|_{L^2(\Omega_i)}
< \delta_1. 
\end{align*}

For any $f_i(x_i)\in L^2(\Omega_i),i=1,\dots,d$, $\Big \Vert \prod_{i=1}^d f_i(x_i)\Big \Vert_{L^2(\Omega)}=\prod_{i=1}^{d}\Vert f_i(x_i) \Vert_{L^2(\Omega_i)}$. 
Denote $e^{(\alpha_{i-1},\alpha_i)}_i(x_i)=h_i^{(\alpha_{i-1},\alpha_i)}(x_i)-\psi_{i}^{(\alpha_{i-1},\alpha_i)}(x_i;\theta_i)$, $M:=\max\limits_i  \Vert h_i^{(\alpha_{i-1},\alpha_i)}\Vert _{L^2(\Omega_i)}$, $\boldsymbol{\alpha}:=\{\alpha_0,\dots,\alpha_d\}$. We obtain
\begin{align*}
    &\Vert g_{TT}-\psi_{\theta}\Vert_{L^2(\Omega)}\\
    =&\Bigg\Vert \sum_{\boldsymbol{\alpha}} h_1^{(\alpha_0,\alpha_1)}(x_1)\cdots   h_d^{(\alpha_{d-1},\alpha_d)}(x_d)- \sum_{\boldsymbol{\alpha}} \Big(h_1^{(\alpha_0,\alpha_1)}(x_1)-e^{(\alpha_0,\alpha_1)}_1(x_1)\Big)\\
    &\cdots   \Big(h_d^{(\alpha_{d-1},\alpha_d)}(x_d)-e^{(\alpha_{d-1},\alpha_d)}_d(x_d)\Big)\Bigg\Vert_{L^2(\Omega)}\\
\leq& \sum_{\boldsymbol{\alpha}} \Bigg\Vert h_1^{(\alpha_0,\alpha_1)}(x_1)\cdots   h_d^{(\alpha_{d-1},\alpha_d)}(x_d)-\Big(h_1^{(\alpha_0,\alpha_1)}(x_1)-e^{(\alpha_0,\alpha_1)}_1(x_1)\Big)\\
&\cdots   \Big(h_d^{(\alpha_{d-1},\alpha_d)}(x_d)-e^{(\alpha_{d-1},\alpha_d)}_d(x_d)\Big) \Bigg\Vert_{L^2(\Omega)}\\
\leq &\sum_{\boldsymbol{\alpha}}((M+\delta_1)^d-M^d)= r^{d-1}\Big((M+\delta_1)^d-M^d\Big).
\end{align*}
Based on triangle inequality, for any $\delta>0$, we can choose $\delta_1$ such that
\begin{align*}
    &\Vert g-\psi_{\theta}\Vert_{L^2(\Omega)}
    \leq \Vert g-g_{TT}\Vert_{L^2(\Omega)}+\Vert g_{TT}-\psi_{\theta}\Vert_{L^2(\Omega)}\\
    &\leq ||g||_{\mathcal{H}^k(\Omega)}\sqrt{(d-1)}\frac{r^{-(k-1)/2}}{\sqrt{k-1}}+ r^{d-1}\Big((M+\delta_1)^d-M^d\Big)\\
    &\leq ||g||_{\mathcal{H}^k(\Omega)}\sqrt{(d-1)}\frac{r^{-(k-1)/2}}{\sqrt{k-1}}+\delta.
\end{align*}
\end{proof}

In the above theorem, we establish a FTTNN approximation error bound. This enables us to establish an approximation result for the target density \(p\). To this end, we adopt the Jensen-Shannon (JS) divergence as a measure of discrepancy between distributions:
\[
JS(p, p_\theta) = \frac{1}{2} KL(p \| m) + \frac{1}{2} KL(p_\theta \| m),
\]
with $m=\frac{1}{2}(p+p_\theta)$.
The JS divergence is non-negative and vanishes if and only if \(p = p_\theta\) almost everywhere.
\begin{theorem}
Let $\Omega=\Omega_1\times\cdots\times\Omega_d\subset\mathbb R^d$ be closed and bounded, with each $\Omega_i\subset\mathbb R$ a closed bounded interval. Equip $\Omega$ with the product Lebesgue measure.
Assume the square root of a PDF, $g=\sqrt{p}\in \mathcal{H}^k(\Omega)(k>1)$, is  a H\"older continuous function with exponent $\alpha>1/2$.
    Then for any  $\delta>0$, there exists $\mathbf{r}=(1,r,\dots,r,1)$
    such that the corresponding functional tensor train density  $p_{\theta}(\mathbf{x})$ satisfies,
    \begin{align}
        JS(p,p_{\theta})\leq 2\ln 2 \Big[||\sqrt{p}||_{\mathcal{H}^k(\Omega)}\sqrt{(d-1)}\frac{r^{-(k-1)/2}}{\sqrt{k-1}}+\delta\Big].
    \end{align}
\end{theorem}
\begin{proof}
Based on the definition of $p_{\theta}$,
\begin{align*}
    p-p_{\theta}&=p-\frac{\psi_{\theta}^2}{Z_{\theta}}=(g-\frac{\psi_{\theta}}{\sqrt{Z_{\theta}}})(g+\frac{\psi_{\theta}}{\sqrt{Z_{\theta}}})
\end{align*}
Applying Cauchy-Schwarz inequality and triangle inequality gives
\begin{align*}
||p-p_{\theta}||_{L^1(\Omega)}=&\int_{\Omega} \Big|g-\frac{\psi_{\theta}}{\sqrt{Z_{\theta}}}\Big|\Big|g+\frac{\psi_{\theta}}{\sqrt{Z_{\theta}}}\Big|d\mathbf{x}\\
\leq &\Big\Vert g-\frac{\psi_{\theta}}{\sqrt{Z_{\theta}}}\Big\Vert_{L^2(\Omega)}\cdot \Big\Vert g+\frac{\psi_{\theta}}{\sqrt{Z_{\theta}}}\Big\Vert_{L^2(\Omega)}\\
\leq & \Big\Vert g-\frac{\psi_{\theta}}{\sqrt{Z_{\theta}}}\Big\Vert_{L^2(\Omega)}\Big[\Vert g \Vert_{L^2(\Omega)}+\Vert \frac{\psi_{\theta}}{\sqrt{Z_{\theta}}} \Vert_{L^2(\Omega)}\Big]\\
&=2\Big\Vert g-\frac{\psi_{\theta}}{\sqrt{Z_{\theta}}}\Big\Vert_{L^2(\Omega)}
\end{align*}
We compute
\begin{align*}
    &\Big\Vert g-\frac{\psi_{\theta}}{\sqrt{Z_{\theta}}}\Big\Vert_{L^2(\Omega)}=\Big\Vert g-\psi_{\theta}+\psi_{\theta}-\frac{\psi_{\theta}}{\sqrt{Z_{\theta}}}\Big\Vert_{L^2(\Omega)}\\
    &\leq \Big\Vert g-\psi_{\theta}\Big\Vert_{L^2(\Omega)}+\Big\Vert \psi_{\theta}-\frac{\psi_{\theta}}{\sqrt{Z_{\theta}}}\Big\Vert_{L^2(\Omega)}=\Big\Vert g-\psi_{\theta}\Big\Vert_{L^2(\Omega)}+\Big |\sqrt{Z_{\theta}} -1\Big|\\
&\leq 2\Big\Vert g-\psi_{\theta}\Big\Vert_{L^2(\Omega)}
\end{align*}
where $\Big |\sqrt{Z_{\theta}} -1\Big|=\Big | \Big\Vert \psi_{\theta}\Big\Vert_{L^2(\Omega)}-\Big\Vert g \Big\Vert_{L^2(\Omega)}\Big|\leq \Big\Vert g-\psi_{\theta}\Big\Vert_{L^2(\Omega)}$.
Hence, we have
\begin{align*}
    ||p-p_{\theta}||_{L^1(\Omega)}\leq 4\Big\Vert g-\psi_{\theta}\Big\Vert_{L^2(\Omega)}.
\end{align*}
The Jensen-Shannnon divergence is known to be bounded by the total variation (TV) distance,
\begin{align*}
    JS(p,p_{\theta})\leq&\ln 2 \cdot TV (p,p_{\theta})=\frac{\ln 2}{2}||p-p_{\theta}||_{L^1(\Omega)}\\
    \leq& 2\ln 2 \Big\Vert g-\psi_{\theta}\Big\Vert_{L^2(\Omega)}\\
    \leq& 2\ln 2 \Big[||\sqrt{p}||_{\mathcal{H}^k(\Omega)}\sqrt{(d-1)}\frac{r^{-(k-1)/2}}{\sqrt{k-1}}+\delta\Big].
\end{align*}
\end{proof}

This bound describes the Jensen–Shannon divergence between the target density $p$ and the Born-FTT-induced density $p_{\theta}$. 
It is obtained by applying the $L^2$ bound to the target wavefunction $\psi=\sqrt{p}$ and then translating the wavefunction error into JS divergence via information-theoretic inequalities. 
The first term is the FTT truncation error for $\sqrt{p}$, decaying as $r$ increases and governed by the smoothness 
$k$ of $\sqrt{p}$. The second term is the network approximation error, which can be made arbitrarily small by reducing $\delta$.
Hence, Born-FTT can approximate the target density in JS divergence by choosing $r$ sufficiently large and the network approximation error sufficiently small.
Motivated by the following chain of inequalities,
\begin{align*}
    JS(p,p_{\theta})\leq \ln 2 \cdot TV (p,p_{\theta}) \leq \ln 2 \sqrt{\frac{1}{2}KL(p||p_{\theta})},
\end{align*}
we minimize the KL divergence in our experiments as a tractable surrogate for the JS divergence.

\section{Numerical experiments} \label{experiments_sec}
\subsection{Application to density estimation}
To evaluate the accuracy of our method,
we estimate the KL divergence using the Monte‑Carlo method on the test set,
\begin{align*}
    &KL(p(\mathbf{x})||p_{\theta}((\mathbf{x}))\approx \frac{1}{N_{test}}\sum_{i=1}^{N_{test}}\Big(\log  p(\mathbf{x}^{(i)})-\log p_{\theta}(\mathbf{x}^{(i)})\Big),\\
\end{align*}
where $\mathbf{x}^{(i)}) \sim p(\mathbf{x})$, $i=1,\dots,N_{test}$.
The functional tensor train rank is set to $\mathbf{r}=(1,r,\dots,r,1)$. The FTTNN consists of subnetworks, each being a fully‑connected network (FCN) with two hidden layers of 100 neurons and using the sin activation function. For training, we use the Adam optimizer with a piecewise constant learning rate schedule: the learning rate is set to $10^{-3}$ for the first 1,000 epochs and then reduced to $10^{-4}$ for the remaining 9,000 epochs. All numerical experiments are implemented in PyTorch.

\subsubsection{Test problem 1: A two-dimensional Gaussian mixture with eight components}
We consider a Gaussian mixture with eight components supported on $[-3,3]^2$,
\begin{align*}
    p(\mathbf{x})=\frac{1}{8}\sum_{k=0}^7 \mathcal{N}(\mathbf{x};\mu_k,\sigma^2 I),
\end{align*}
with $\mu_k=[R\cos \theta_k,R\sin \theta_k]^T$, $\theta_k=\frac{2\pi k}{8},\ k=0,\dots,7$. We set $R=2.0$, $\sigma=0.15$.

The FTT rank of FTTNN  is set to $r=8$.
A total of 20,000 samples are drawn from $p(\mathbf{x})$, with 15,000 assigned to the training set and the other 5,000 to the test set.
To compute the normalization factor in \eqref{loss1},
we decompose each $\Omega_i, i=1,\dots,d$ into 20 equal subintervals and choose 20 quadrature points on each subinterval. We evaluate and compare the performance of Born-FTT and RealNVP.

\begin{figure}
    \centering
    \includegraphics[width=1.0\linewidth]{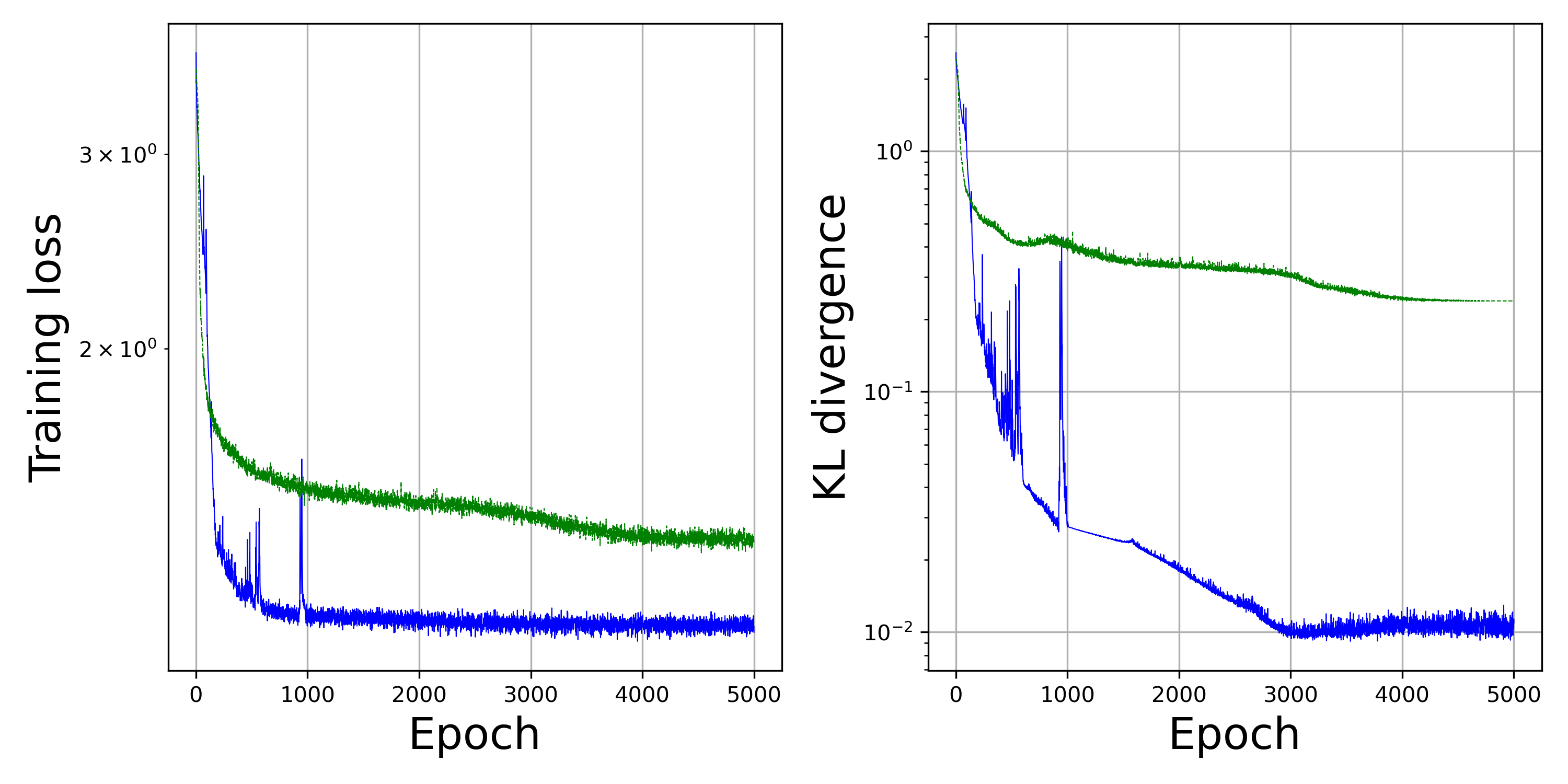}
    \caption{Left: training loss. Right: KL divergence evaluated on the test set; the blue curve is Born-FTT and the green curve is RealNVP.}
    \label{test1_png}
\end{figure}

\begin{figure}
    \centering
    \includegraphics[width=0.8\linewidth]{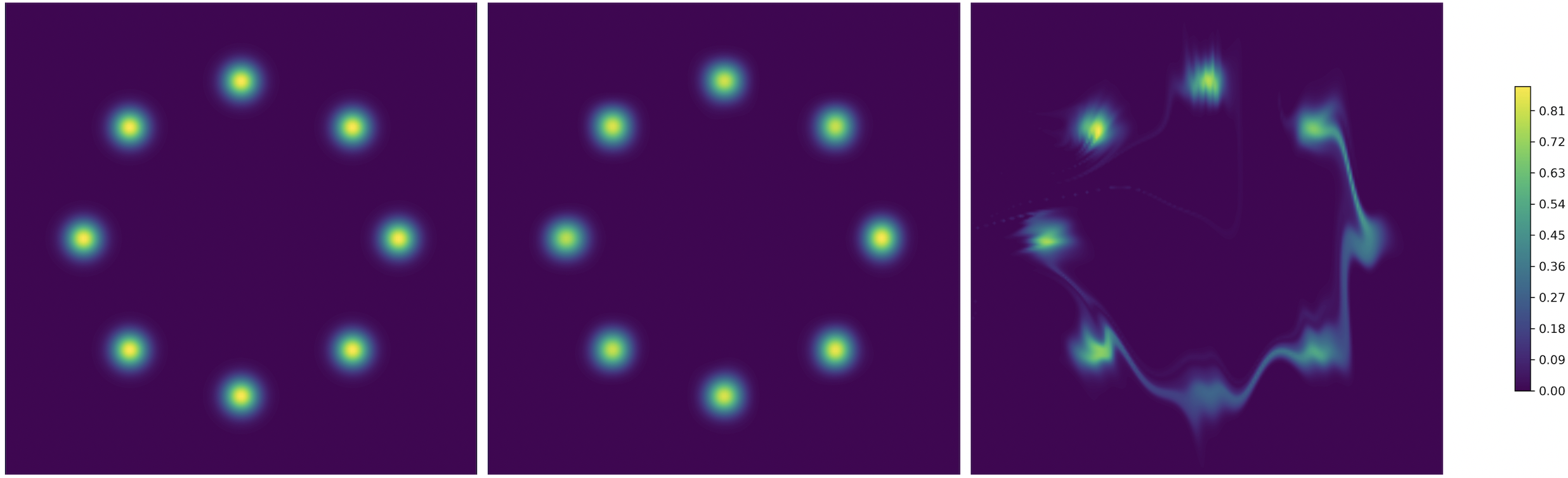}
    \caption{Left: true density. Middle: estimated density by Born-FTT. Right: estimated density by RealNVP, test problem 1.}
    \label{td1}
\end{figure}

\begin{figure}
    \centering
    \includegraphics[width=0.8\linewidth]{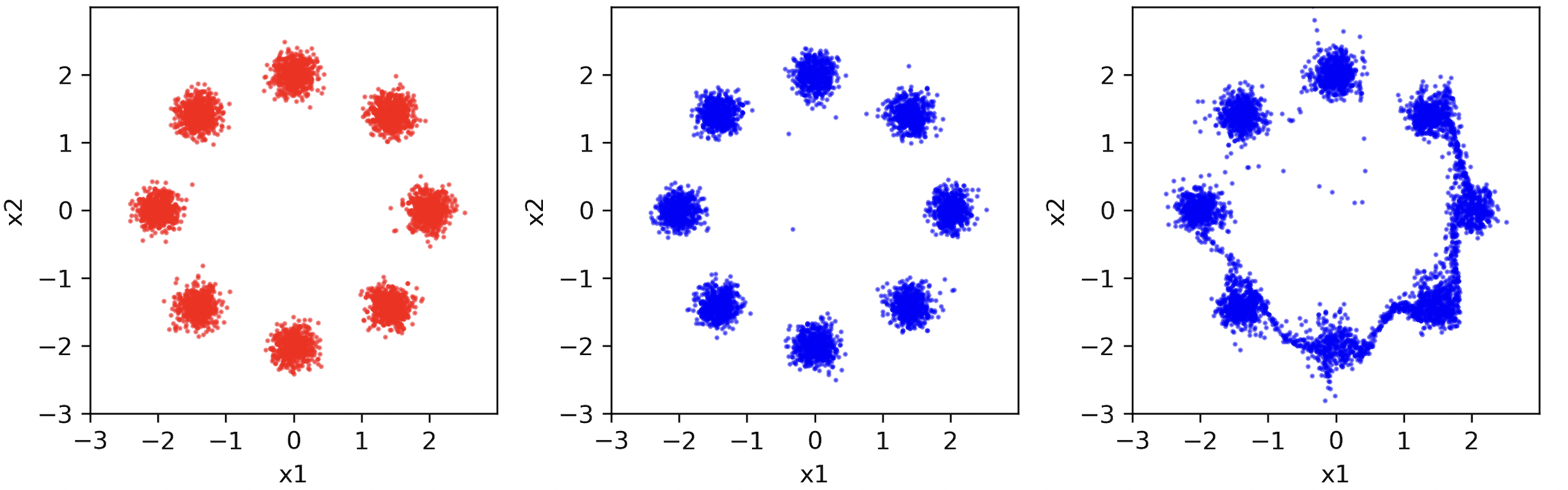}
    \caption{Left: true samples. Middle: generated samples by Born-FTT. Right: generated samples by RealNVP, test problem 1.}
    \label{ts1}
\end{figure}

Figure \ref{test1_png} presents the training loss and KL divergence for Born-FTT and RealNVP, showing that Born-FTT achieves higher accuracy.
The continuously decreasing KL metrics demonstrate that Born-FTT effectively reduces the discrepancy between the approximated distribution and the target distribution.
Figure \ref{td1} shows that the density estimated by Born-FTT closely matches the true density, whereas the density estimated by RealNVP exhibits some discrepancies. As shown in Figure \ref{ts1}, the samples generated by Born-FTT agree better with the true samples than those generated by RealNVP.

\begin{figure}
    \centering
    \includegraphics[width=1.0\linewidth]{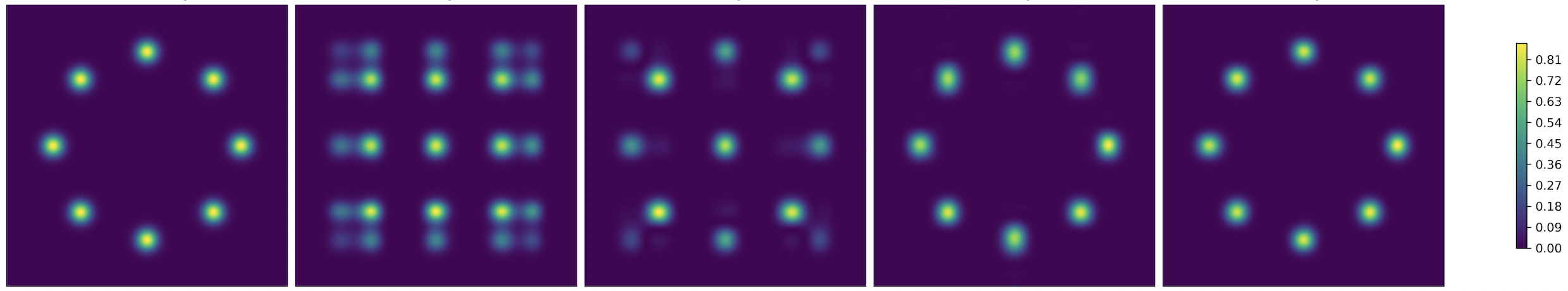}
    \caption{Estimated densities by Born-FTT for different ranks, test problem 1. The leftmost panel shows the true density, and the remaining panels show the Born-FTT estimates with $r=1,2,4,8$, from left to right.}
    \label{rank_comparison}
\end{figure}

\begin{figure}
    \centering
    \includegraphics[width=0.4\linewidth]{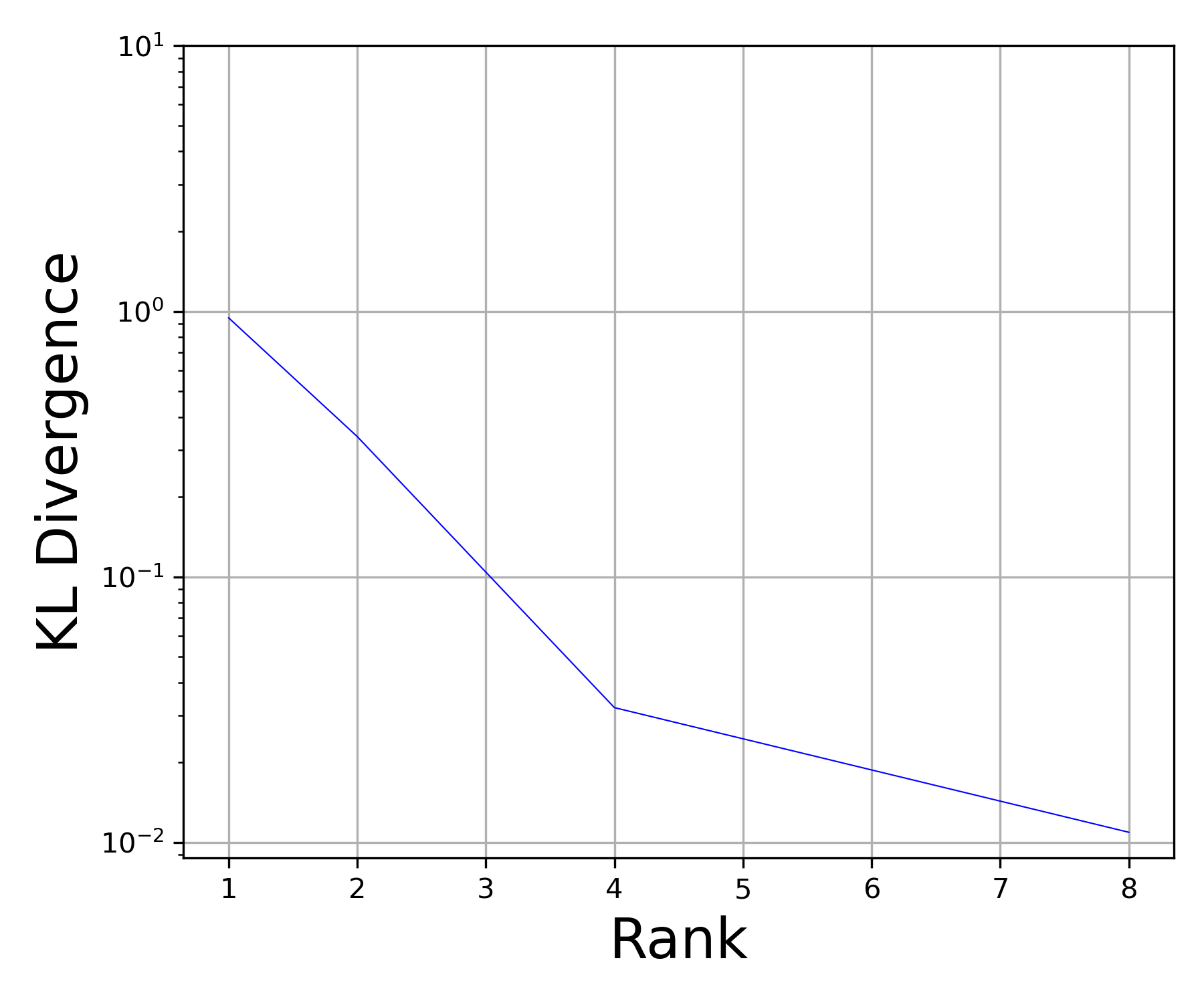}
    \includegraphics[width=0.4\linewidth]{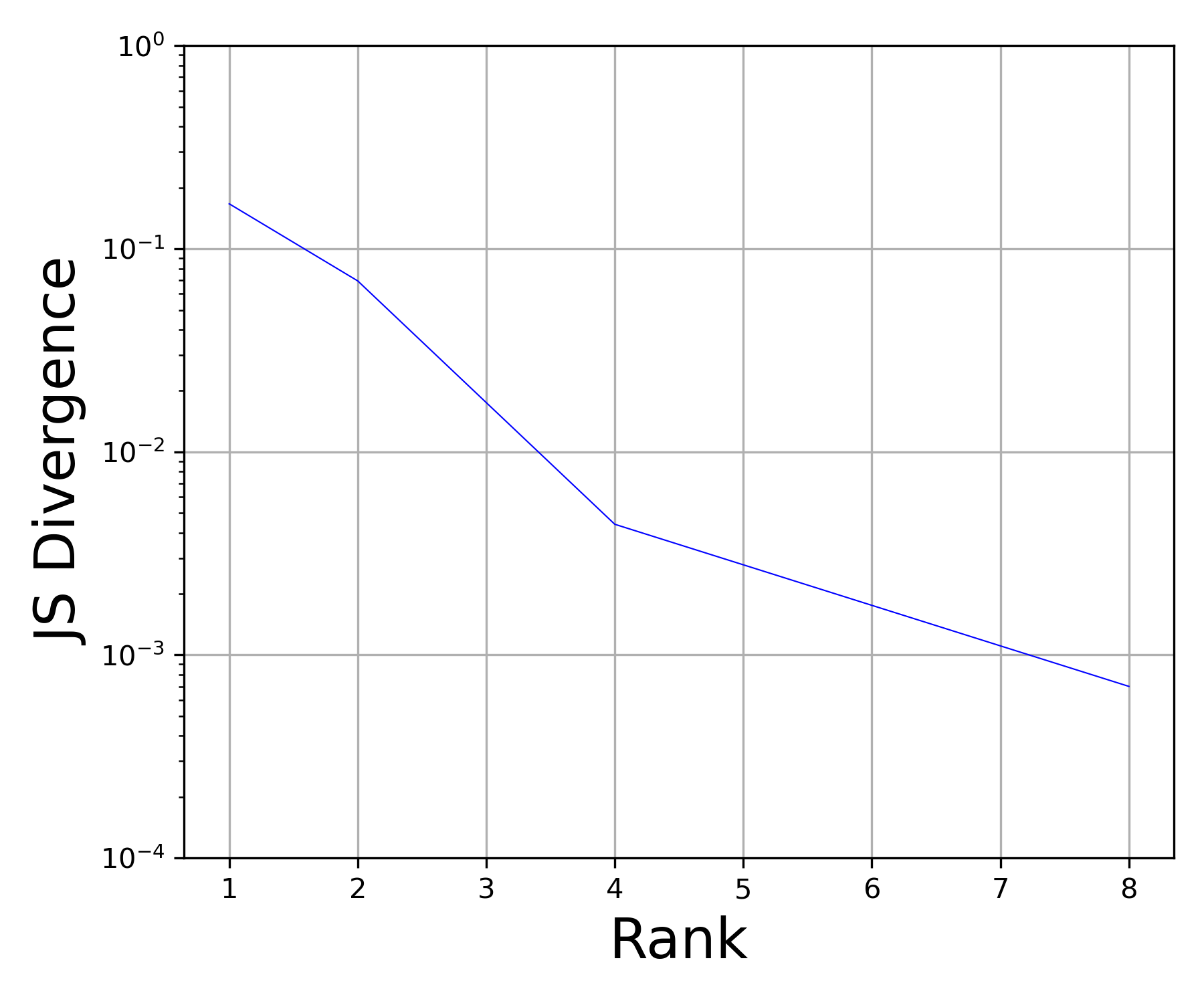}
    \caption{Dependence of the estimated quality on the rank of Born-FTT, test problem 1.}
    \label{rank_likelihood}
\end{figure}

Rank is the most important hyperparameter in our Born-FTT and affects its expressive capacity.
The dependence of the estimated density on rank is illustrated in Figure \ref{rank_comparison}, 
where if the rank is not large enough, the estimated density may not capture the true density accurately. 
Figure \ref{rank_likelihood} shows that the KL divergence and JS divergence on the test set decrease with rank, indicating that higher ranks enhance the model's ability to capture complex distributions.

\subsubsection{Test problem 2:  high-dimensional bimodal distribution}
We consider a high-dimensional bimodal distribution supported on $[-15,15]^4$,
\begin{align*}
p(\mathbf{x})=\beta_1p_1(\mathbf{x})+\beta_2p_2(\mathbf{x}),
\end{align*}
where $p_1(\mathbf{x})\sim \mathcal{N}(\mathbf{x};\mu_1,\Sigma_1')$ and $p_2(\mathbf{x})\sim \mathcal{N}(\mathbf{x};\mu_2,\Sigma_2')$. We set 
\begin{align*}
    &\beta_1=0.55, \beta_2=0.45,\mu_1=[-1,-1,-0.3,-0.3]^T,\mu_2=[2,2,0.6,0.6]^T\\
    &\Sigma_1'=\left[
    \begin{array}{cc}
\Sigma_1 &\mathbf{0} \\
\mathbf{0}& 0.6\Sigma_1
\end{array}
    \right],\quad 
    \Sigma_2'=\left[
    \begin{array}{cc}
\Sigma_2 &\mathbf{0} \\
\mathbf{0}& 0.6\Sigma_2
\end{array}
    \right],
\end{align*}
with $\Sigma_1=\left[
\begin{array}{cc}
6.12186142 & -0.26372569 \\
-0.26372569 & 1.81664391
\end{array}
\right]$, $\Sigma_2=\left[
\begin{array}{cc}
2.8828528 & -0.70234742\\
-0.70234742 &2.69199911
\end{array}
\right]$.

\begin{figure}
    \centering
    \includegraphics[width=0.6\linewidth]{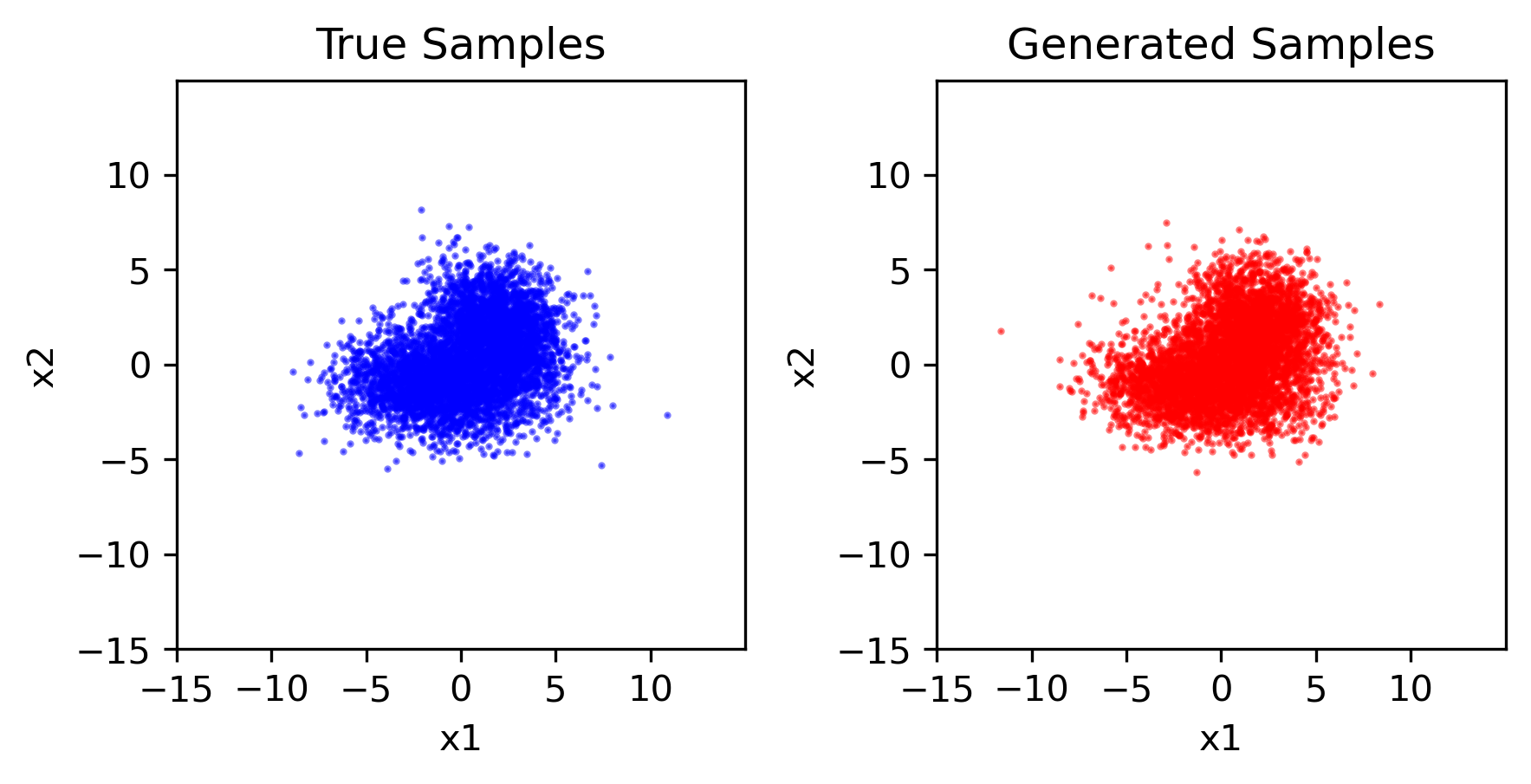}
    \includegraphics[width=0.6\linewidth]{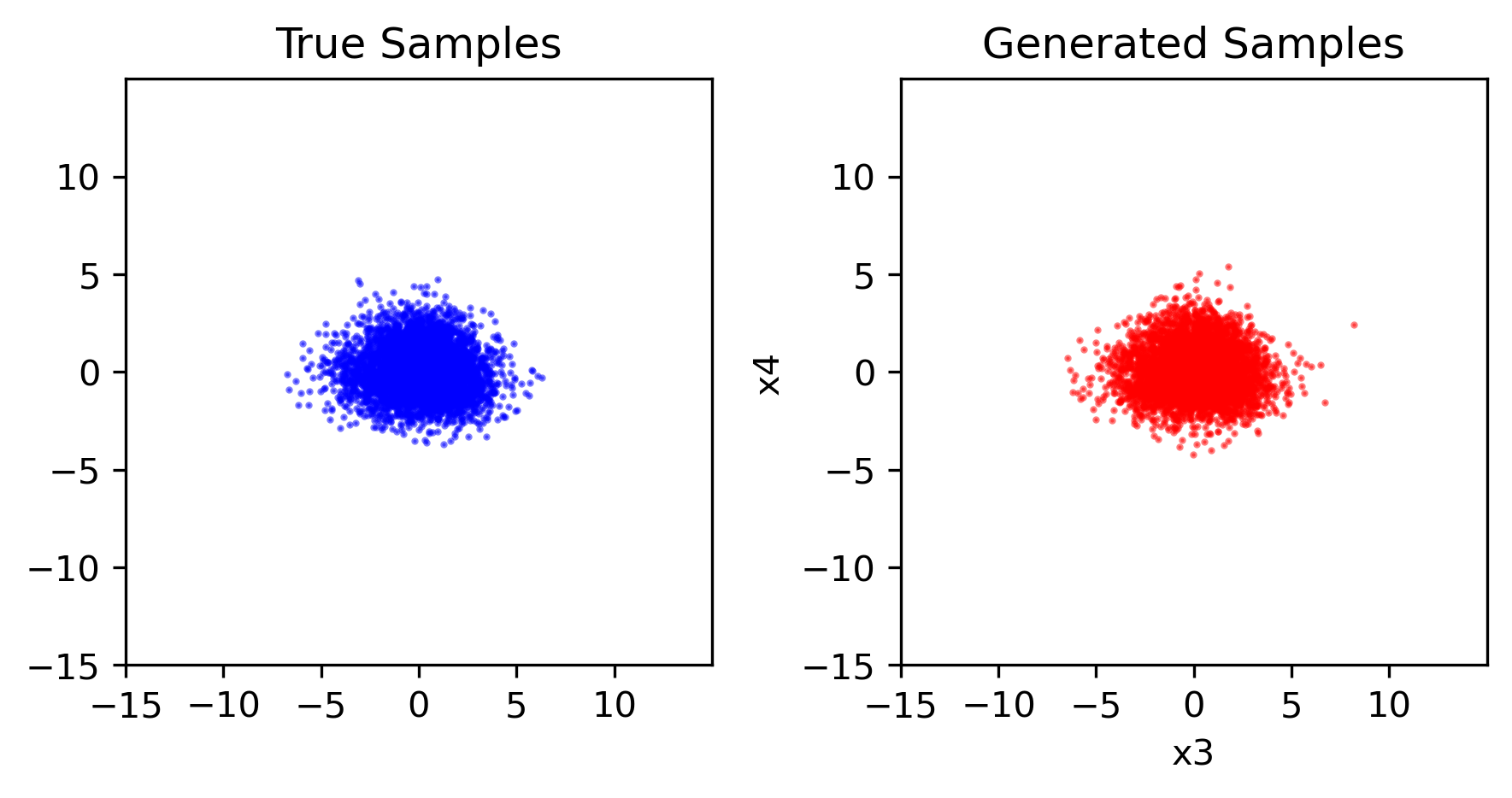}
    \caption{Comparison of true and generated samples projected to the $(x_1,x_2)$-plane and the $(x_3,x_4)$- plane, test problem 2.}
    \label{t2s}
\end{figure}

The FTT rank for the FTTNN is fixed as $r=2$.
We draw a total of 40,000 samples from the distribution $p(\mathbf{x})$. The dataset is partitioned such that 30,000 samples constitute the training set, and the other 10,000 constitute the test set. For calculating the normalization factor, each $\Omega_i, i=1,\dots,d$, is divided into 20 equally spaced subintervals, with 20 quadrature points placed on each subinterval. 
We compare the samples generated by Born-FTT and the true samples in Figure \ref{t2s}, where the generated samples match closely the true samples.

\subsubsection{Test problem 3:  logistic distribution with holes}
We now turn to the problem of density estimation for a logistic distribution with holes defined on a bounded domain $[-10,10]^d$,
\begin{equation*}
p(\mathbf{x}) = \frac{1_B(\mathbf{x}) \prod_{i=1}^d \rho(x_i; 0, s)}{\int_{B} \prod_{i=1}^d \rho(x_i; 0, s) \, \mathrm{d}\mathbf{x}},
\end{equation*}
where \(B \subset \Omega\) is the domain admitting the following constraint
\begin{equation*}
\left\| R_{\gamma, \theta_j} \left[ x_j, x_{j+1} \right]^{\mathrm{T}} \right\|_2 \geq C, \quad j = 1, \dots, d-1,
\end{equation*}
with
\begin{equation*}
R_{\gamma, \theta_j} = 
\begin{bmatrix}
\gamma & 0 \\
0 & 1
\end{bmatrix}
\begin{bmatrix}
\cos \theta_j & -\sin \theta_j \\
\sin \theta_j & \cos \theta_j
\end{bmatrix},
\quad
\theta_j = 
\begin{cases}
\frac{\pi}{4}, & \text{if } j \text{ is even;} \\
\frac{3\pi}{4}, & \text{otherwise.}
\end{cases}
\end{equation*}
\(1_B(\cdot)\) is an indicator function with \(1_B(\mathbf{x}) = 1\) if \(\mathbf{x} \in B\); 0 otherwise.
\(\rho(x_i; 0, s)\) denotes the probability density function (PDF) of a logistic distribution with location parameter \(0\) and scale parameter \(s\), evaluated at \(x_i\).

\begin{figure}
    \centering
    \includegraphics[width=0.6\linewidth]{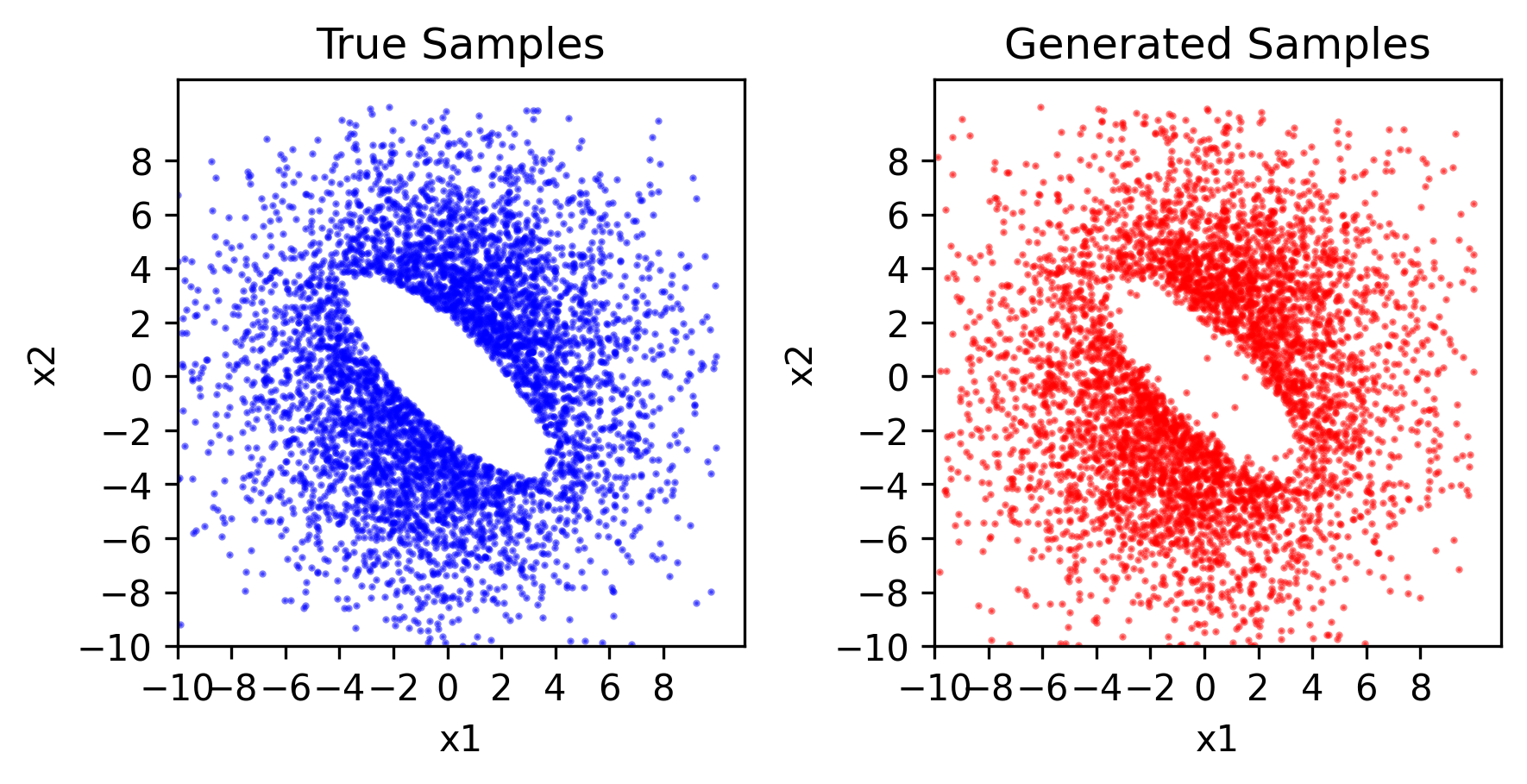}
    \includegraphics[width=0.6\linewidth]{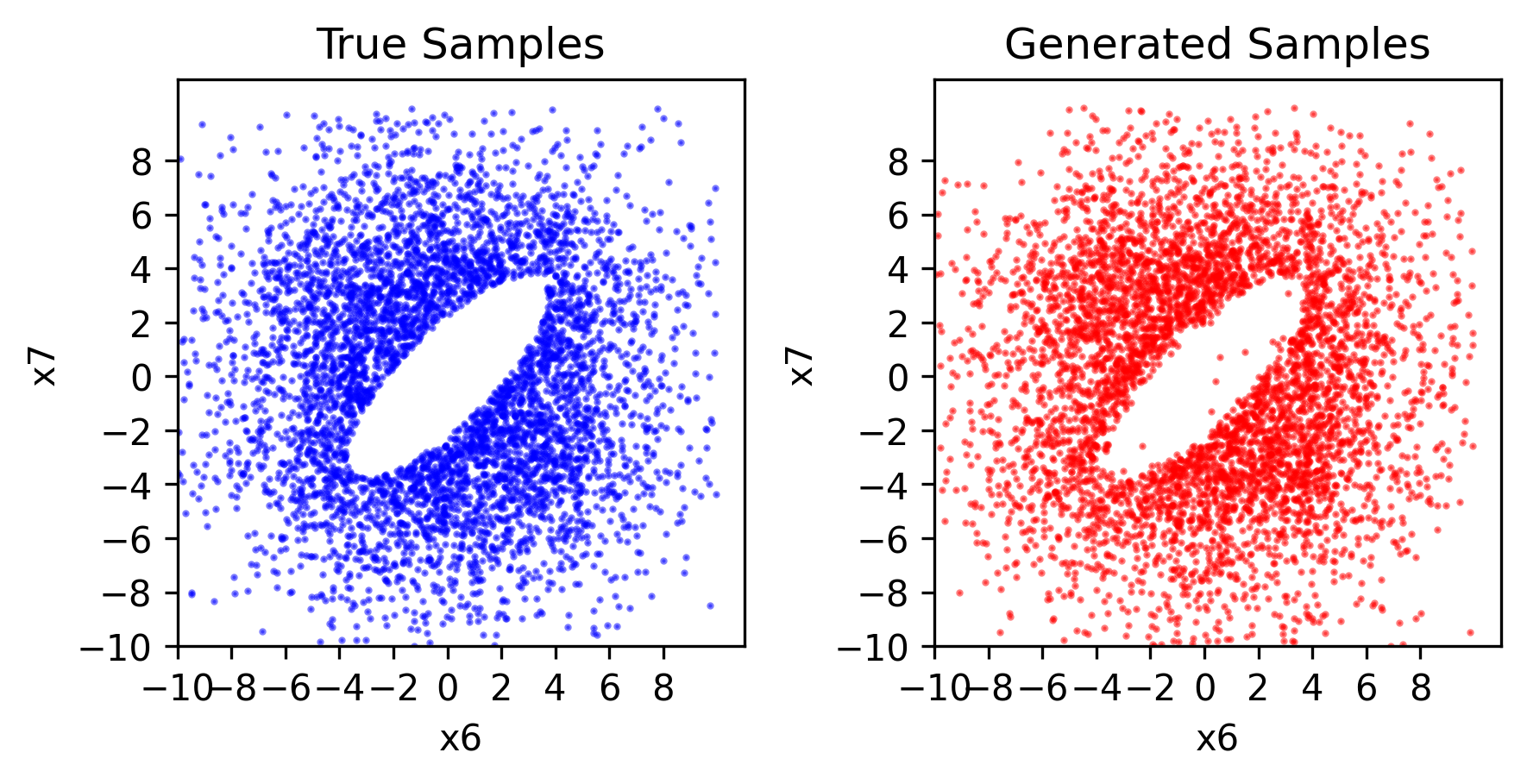}
    \caption{Comparison of true and generated samples projected to the $(x_1,x_2)$-plane and the $(x_6,x_7)$- plane, test problem 3.}
    \label{t3s}
\end{figure}

We set $d=8,C=5,\gamma=3$ and $s=2$. The FTT rank is set to $r=8$. We use a total of 400,000 samples, splitting them evenly into a training set and a test set of 200,000 each. To evaluate the normalization factor, every $[-10,10]$ is discretized into 20 equal-length subintervals, each assigned 20 quadrature points. 
Figure \ref{t3s} provides a comparison between the samples generated by Born-FTT and the true samples, revealing that the generated samples closely match the latter.

\subsection{Application to real world data}
We adopt the same loss function as described in the previous section, i.e., minimizing the KL divergence (see \eqref{loss1}).
Since we do not know the real world data distribution $p(\mathbf{x})$, 
we cannot use KL divergence as a metric to evaluate the accuracy of our method. 
Instead, we compute the average test log likelihood, i.e., $\frac{1}{N_{test}}\sum_{i=1}^{N_{test}}\log p_{\theta}(\mathbf{x}^{(i)})$. 

We conduct experiments on two datasets, namely POWER and GAS, with the data sourced from \url{https://github.com/francois-rozet/uci-datasets/}. 
The dataset is randomly partitioned as follows: 10\% of the dataset are reserved as the test set $\mathcal{X}_{test}$. From the remaining 90\% of the dataset, we further extract 90\% as the training set $\mathcal{X}_{train}$. Table \ref{details} gives the dimensionality and the number of training and test sets for the two
datasets.
\begin{table}[htbp]
 \caption{Dimensionality and number of training and test sets.}
    \label{details}
\begin{center}
  \begin{tabular}{|c|c|c|c|} \hline
    &d &  $N_{train}$ &$N_{test}$  \\ \hline
 POWER& 6&  1,659,917 &204,928 \\ \hline
 GAS&  8& 852,174 &105,206\\ \hline
  \end{tabular}
\end{center}
\end{table}
We define the domain of the samples as the Cartesian product of per‑dimensional intervals:
\[
\mathcal{D} = [a_1, b_1] \times [a_2, b_2] \times \cdots \times [a_d, b_d],
\]
where for each dimension $i$,
\[
a_i = \min_{x \in \mathcal{X}_{\text{train}}} x_i - \delta, \qquad
b_i = \max_{x \in \mathcal{X}_{\text{train}}} x_i + \delta,
\]
with $\delta$ denoting a small positive padding. The padding is included to accommodate possible test samples that fall slightly outside the observed training range, thus ensuring that the model remains well-defined and numerically stable on a slightly enlarged support.

The functional tensor train rank is set to $\mathbf{r}=(1,r,\dots,r,1)$. The FTTNN consists of subnetworks, each being a fully-connected network (FCN) with two hidden layers of 32 neurons and using the tanh activation function. We use the Adam optimizer with a learning rate of $10^{-4}$ for 2,000 epochs. 
\begin{table}[htbp]
 \caption{Average test log-likelihood for several neural-network-based models and Squared TTDE. }
    \label{ATLL}
\begin{center}
  \begin{tabular}{|c|c|c|} \hline
     &  POWER &GAS  \\ \hline
  Real NVP \cite{dinh2016density}  &0.17 &8.33\\ \hline
  Glow \cite{kingma2018glow} &0.17 &8.15 \\ \hline
  FFJORD \cite{grathwohl2019ffjord}&0.46 &8.59 \\ \hline
  Flow Matching \cite{lipman2022flow}&0.39 &8.69 \\ \hline
  Squared TTDE \cite{novikov2021tensor}&0.46 &8.93 \\ \hline
   \textbf{Born-FTT (ours)}& \textbf{0.93}  & \textbf{11.60} \\ \hline
  \end{tabular}
\end{center}
\end{table}

\subsubsection{Six-dimensional datasets (POWER)}
The POWER dataset records minute‑by‑minute electricity consumption of a single household over 47 months. The original nine variables are: Date, Time, Global active power, Global reactive power, Voltage, Global intensity, and three submeterings (Submetering1, Submetering2, Submetering3). For density‑estimation benchmarks, it is typically preprocessed into six dimensions by discarding the date and reactive power, adding small noise to avoid ties, and treating the data as i.i.d. samples.

The FTT rank of FTTNN  is set to $r=16$. To compute the normalization factor, we partition $[a_i,b_i], i=1,\dots,d$ into 20 equal subintervals and select 20 quadrature points per subinterval. 
Born-FTT is compared with the other methods reported in \cite{novikov2021tensor}.
All methods adopt identical data preprocessing and identical training/test sets to ensure a fair comparison.
Table \ref{ATLL} reports the average test log-likelihood for several neural-network-based models and Squared TTDE, showing that Born-FTT achieves the best performance. 

\subsubsection{Eight-dimensional datasets (GAS)}
The GAS dataset contains readings from 16 chemical sensors exposed to gas mixtures over 12 hours. The raw 19‑dimensional data are preprocessed by selecting only the ethylene–CO mixture file and removing highly correlated features, reducing the dimension to 8. The resulting samples are then treated as i.i.d. for density estimation.

We set the FTT rank to $r=16$ and compute the normalization factor by partitioning $[a_i,b_i], i=1,\dots,d$
into 50 equal subintervals, with 20 quadrature points chosen per subinterval. 
On the GAS dataset, Table \ref{ATLL} reports the average log-likelihood, where Born-FTT achieves the highest value, indicating the best performance.

\subsection{Application to solving PDEs}
We begin with a four-dimensional test problem and subsequently extend our approach to the high-dimensional Fokker–Planck equation. Unlike common neural network approaches for solving PDEs that rely on sampling collocation points to compute the loss function, our method leverages the tensor train format inherent to the Born-FTT framework. This allows us to directly reformulate the high-dimensional integral in the loss function into a set of one-dimensional integrals, which can then be efficiently and accurately evaluated using Gauss–Legendre quadrature. 
Hence, Born-FTT makes PDE residual losses sampling-free.

To evaluate the accuracy of Born-FTT, the relative errors are defined by
\begin{equation}\label{rl}
    \text{Relative error}=\frac{\Vert p_{\theta}(\mathbf{x})-p(\mathbf{x}) \Vert_2}{\Vert p(\mathbf{x}) \Vert_2},
\end{equation}
where $p_{\theta}(\mathbf{x})$ 
is the solution approximated by Born-FTT, and $p(\mathbf{x})$ is the exact solution.
\subsubsection{Four-dimensional test problem}
To begin with, we consider a four‑dimensional test problem with homogeneous Neumann boundary condition,
\[
\begin{cases}
-\Delta p(\mathbf{x})+p(\mathbf{x})= f(\mathbf{x}), & x \in \Omega=(0,\pi)^4, \\[8pt]
\int_{\Omega} p(\mathbf{x})=1,\ p(\mathbf{x})\geq 0,  &
\end{cases}
\]
with $f(\mathbf{x})=\frac{8}{9\pi^4}(5\cos{x_1}\cos{x_2}\cos{x_3}\cos{x_4}+\frac{9}{8})$. 
The exact solution is $p(\mathbf{x})=\frac{8}{9\pi^4}(\cos{x_1}\cos{x_2}\cos{x_3}\cos{x_4}+\frac{9}{8})$.

In the framework of Born-FTT, we approximate $p(\mathbf{x})$ by $p_{\theta}(\mathbf{x})=\frac{|\psi_{\theta}(\mathbf{x})|^2}{Z_{\theta}}$. 
each FTT core $\psi_i(x_i;\theta_i)$ is constructed in the following way such that $p_{\theta}(\mathbf{x})$ satisfy homogeneous Neumann boundary condition,
\begin{align*}
    \psi_i(x_i;\theta_i)=\tilde{\psi}_i(\cos(x_i);\theta_i),
\end{align*}
where $\tilde{\psi}_{\theta}$ is a fully connected neural network.
$\theta$ is obtained by minimizing $\int_{\Omega} \Big(-\Delta p_{\theta}(\mathbf{x})+p_{\theta}(\mathbf{x})- f(\mathbf{x})\Big)^2 d\mathbf{x}$, which is equivalent to minimizing the following loss function,
\begin{align*}
    \mathcal{L}(\theta)
    &=\int_{\Omega}\Big( (\Delta p_{\theta}(\mathbf{x}))^2-2p_{\theta}(\mathbf{x})\Delta p_{\theta}(\mathbf{x}) +p_{\theta}^2(\mathbf{x}) +2f\Delta p_{\theta}(\mathbf{x})-2fp_{\theta}(\mathbf{x})\Big)  d\mathbf{x}
\end{align*}
Since addition, multiplication, and differentiation are FTT-preserving operations, the integrand of $\mathcal{L}(\theta)$ also admits an FTT format. Hence, we compute the loss function
\begin{align*}
    &\mathcal{L}(\theta)=\int_{\Omega}F_1(x_1)F_2(x_2)F_3(x_3)F_4(x_4) dx_1dx_2dx_3 dx_4\\
    &=\int_0^{\pi}F_1(x_1)dx_1\int_0^{\pi}F_2(x_2)dx_2\int_0^{\pi}F_3(x_3)dx_3\int_0^{\pi}F_4(x_4)dx_4\\
    &\approx\Bigg(\sum_{i_1=1}^{n_1}w_1^{(i_1)}F_1(x_1^{(i_1)})\Bigg)\Bigg(\sum_{i_2=1}^{n_2}w_2^{(i_2)}F_2(x_2^{(i_2)})\Bigg)\Bigg(\sum_{i_3=1}^{n_3}w_3^{(i_3)}F_3(x_3^{(i_3)})\Bigg)\Bigg(\sum_{i_4=1}^{n_4}w_4^{(i_4)}F_4(x_4^{(i_4)})\Bigg),
\end{align*}
where $X:=\{x_j^{(i_j)}\}_{i_j=1,j=1}^{n_j,4}$ denotes quadrature points and $W:=\{w_j^{(i_j)}\}_{i_j=1,j=1}^{n_j,4}$ are the quadrature weights. 

\begin{figure}
	\centering
     \subfloat[][The training loss]{\includegraphics[width=.5\textwidth]{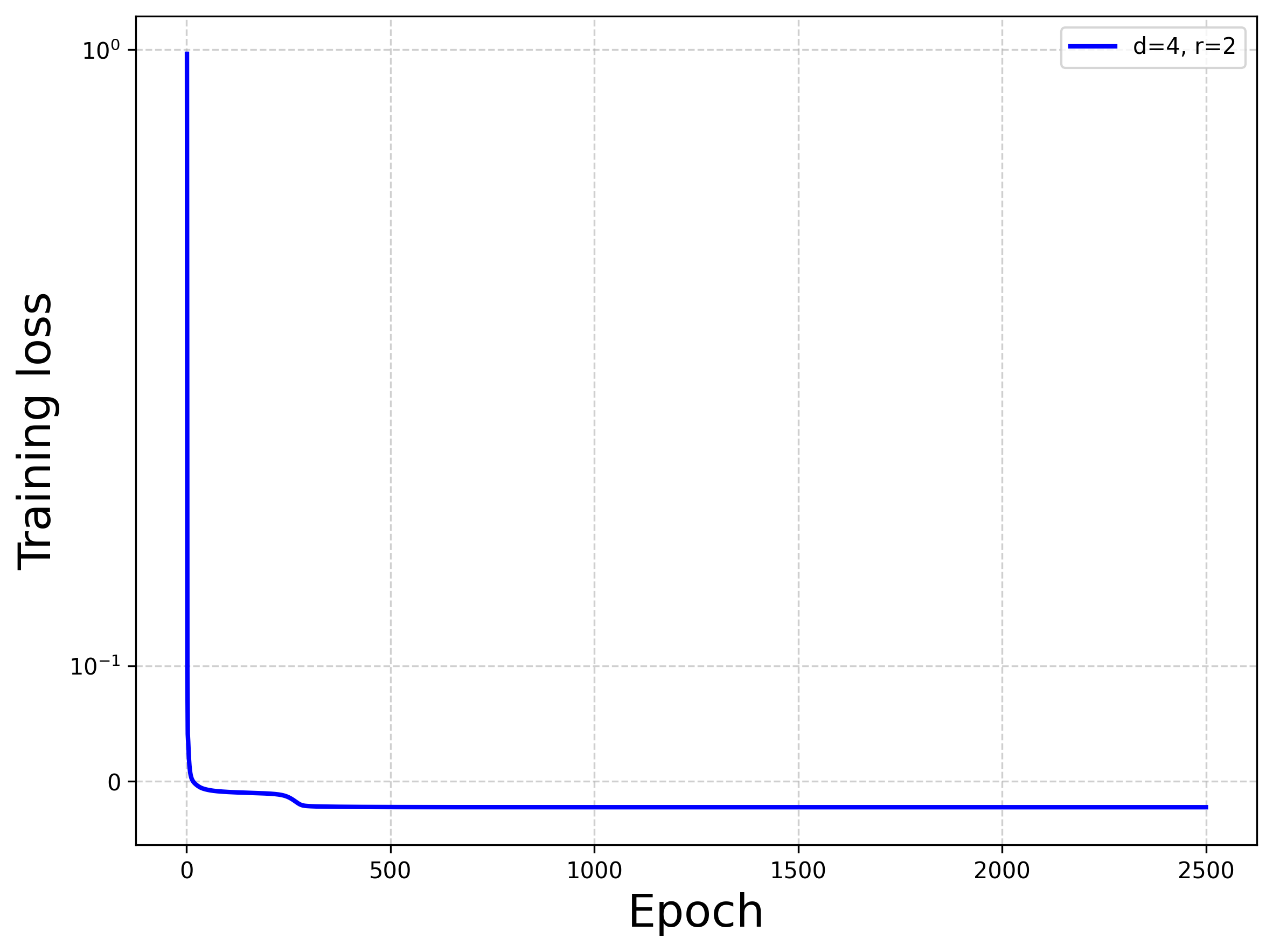}}
     \subfloat[][The relative error of $p(\mathbf{x})$]{\includegraphics[width=.5\textwidth]{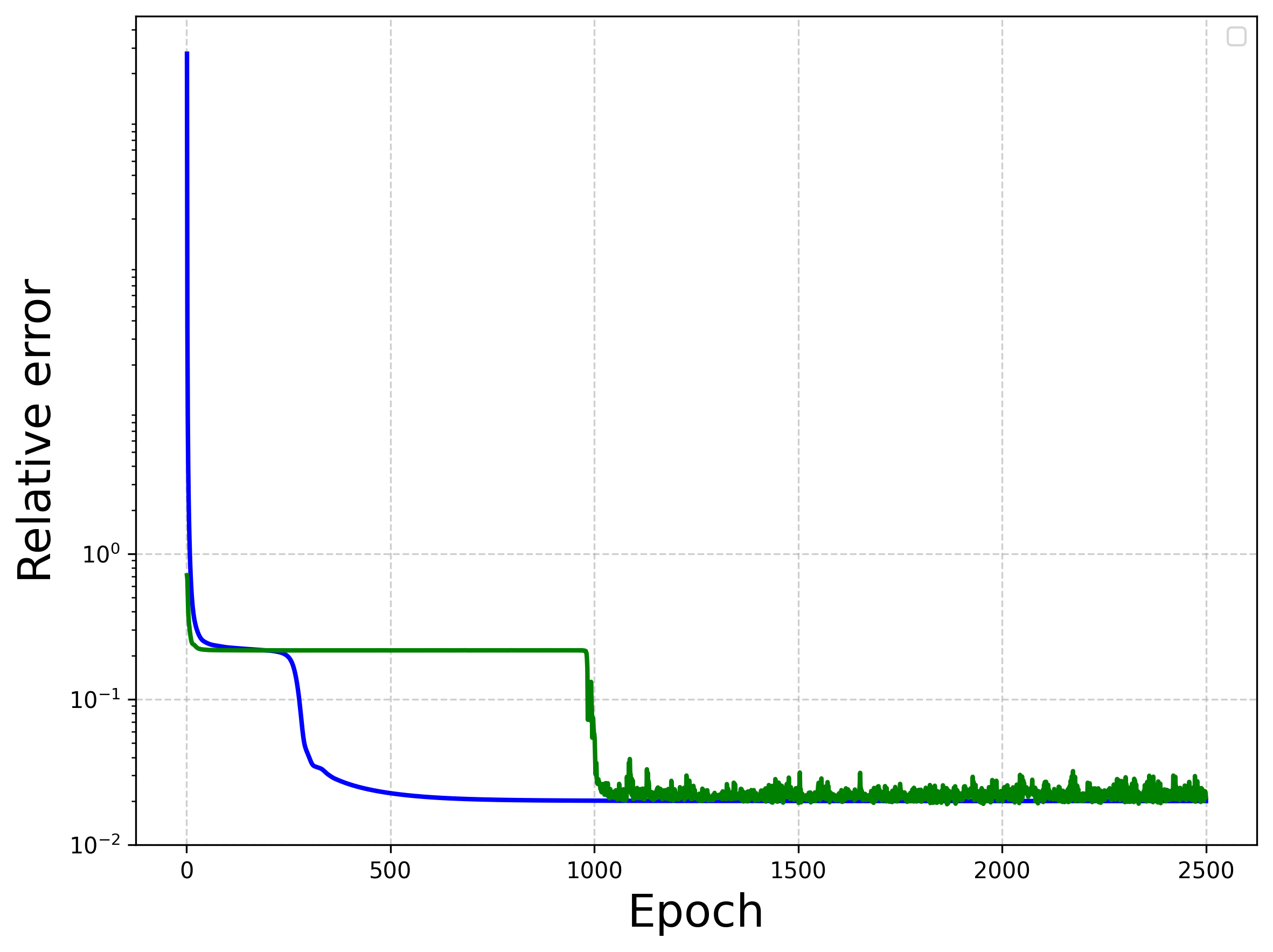}}
     \caption{Training dynamics for the four-dimensional test problem. The blue curve corresponds to Born-FTT, and the green curve to Born-FTT without direct integration.}
    \label{d4_plot}
\end{figure}

We set the FTTNN rank to $r=2$.
In this test problem, the one-dimensional domain $(0,\pi)$ is divided into 50 subintervals, with
20 quadrature points selected within each subinterval. This yields $n_i=50\times 20=1000$ quadrature points along each coordinate direction, i.e., $n_1=n_2=n_3=n_4=1000$. These quadrature points are applied to compute the normalization factor and the loss function. We choose tanh as the activation function. The training hyperparameter are specified as follows: the Adam optimizer runs for a maximum of 2500 epochs with a learning rate $0.01$. We uniformly sample 50,000 points from $(0,\pi)^4$ as the test set, which is used to evaluate the relative errors throughout training.
The training dynamics are illustrated in Figure \ref{d4_plot}. We observe that the relative error decreases rapidly at the early stage and then converges to $2.0\times 10^{-2}$.
Born-FTT is also compared with a variant, Born-FTT without direct integration, in which the integral $\int_{\Omega} \Big(-\Delta p_{\theta}(\mathbf{x})+p_{\theta}(\mathbf{x})- f(\mathbf{x})\Big)^2 d\mathbf{x}$
is computed by Monte Carlo sampling.
Figure \ref{d4_plot} shows that the relative error of Born-FTT converges faster than that of the variant without direct integration.

\subsubsection{Fokker-Planck equation}
In this test problem, the Fokker-Planck equation considered is 
\[
\begin{cases}
-\nabla \cdot [p(\mathbf{x})\mathbf{\mu}(\mathbf{x})]+\Delta p(\mathbf{x})= 0, & x \in \mathbb{R}^8, \\[8pt]
\int_{\Omega} p(\mathbf{x})=1,\ p(\mathbf{x})\geq 0,  &
\end{cases}
\]
with $\mathbf{\mu}(\mathbf{x})=(-4x_1^3,-4x_2^3,\dots,-4x_8^3)$. Its exact solution is $p(\mathbf{x})=\prod_{i=1}^8\frac{1}{1.8128}\exp{(-x_i^4)}$. 

Since the Fokker–Planck equation is defined on the unbounded domain $\mathbb{R}^8$, we truncate the spatial domain to a sufficiently large bounded domain \(\Omega=[-2,2]^8\) for numerical computation. The truncation boundary is chosen such that the probability mass outside \(\Omega\) is negligible. The loss function is defined as:
\begin{align*}
    \mathcal{L}(\theta)=\int_{\Omega} |-\nabla \cdot [p_{\theta}(\mathbf{x})\mathbf{\mu}(\mathbf{x})]+\Delta p_{\theta}(\mathbf{x})|^2 d\mathbf{x}+\beta \frac{1}{N_{bc}}\sum_{i=1}^{N_{bc}} |p(\mathbf{x}_{bc}^{(i)})|^2,
\end{align*}
where \(\beta\) serves as a weighting hyperparameter to balance between residual loss and boundary loss.
The boundary points $\{\mathbf{x}_{bc}^{(i)}\}_{i=1}^{N_{bc}}$ are uniformly sampled on the boundary.

\begin{figure}[!htb]
	\centering
     \subfloat[][The training loss]{\includegraphics[width=.5\textwidth]{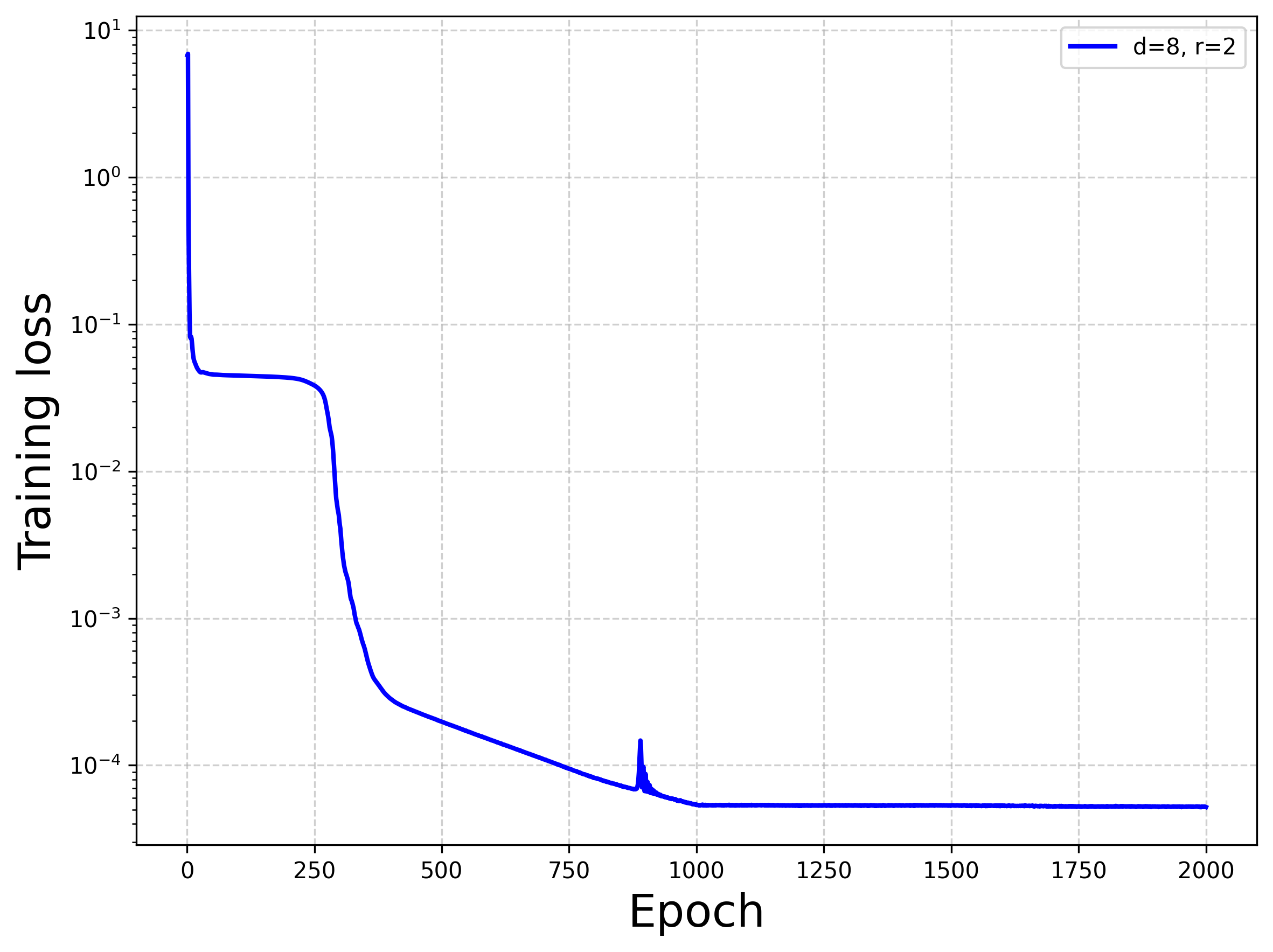}}
     \subfloat[][The relative error of $p(\mathbf{x})$]{\includegraphics[width=.5\textwidth]{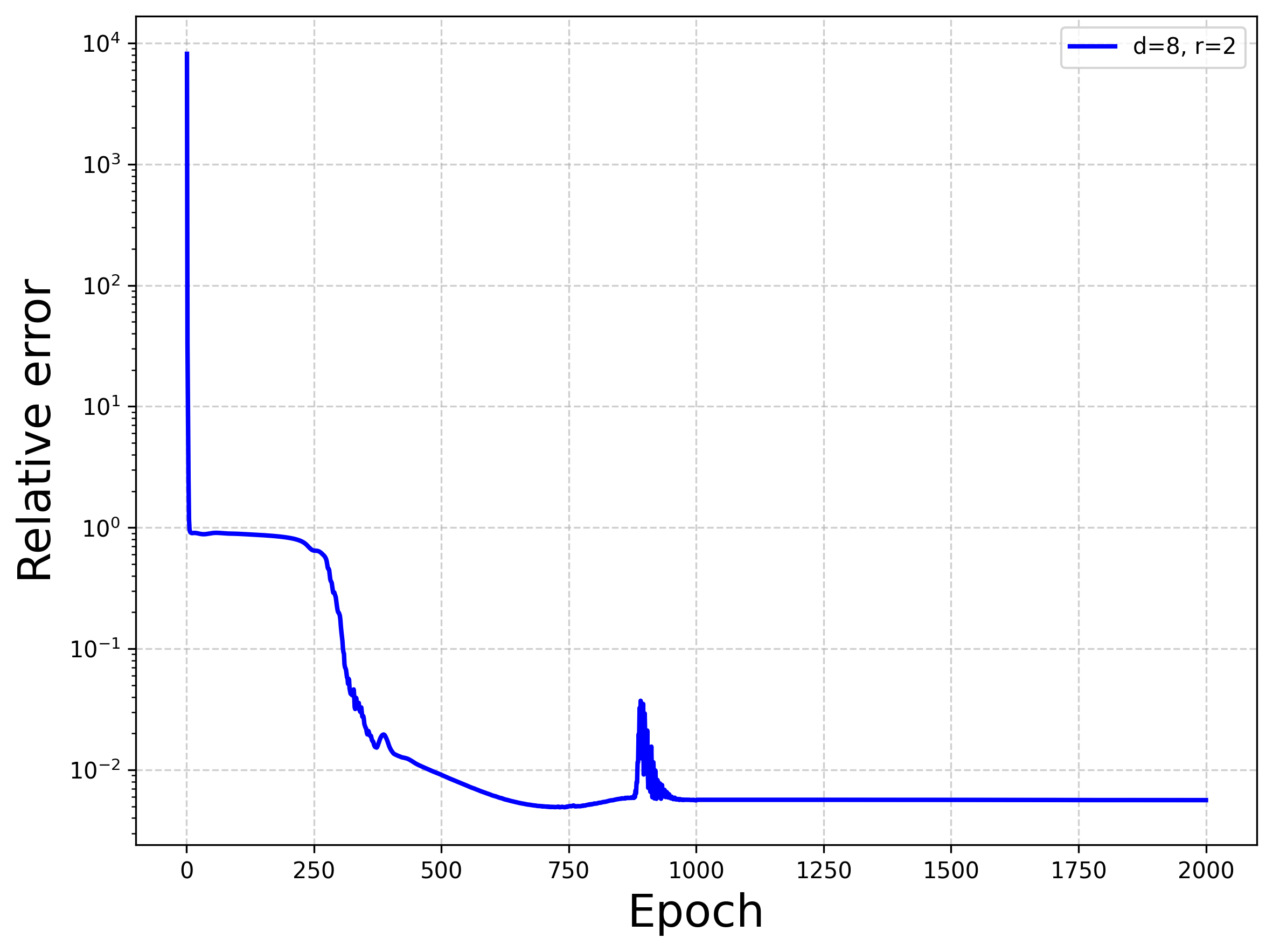}}
	\caption{The training dynamics for eight-dimensional Fokker-Planck equation.}
    \label{d8_plot}
\end{figure}

For this test problem, we set the FTTNN rank to \(r=2\). We using the sin activation function. The one-dimensional domain \((-2,2)\) is partitioned into 20 subintervals, and 20 quadrature points are used in each subinterval. $\beta$ and $N_{bc}$ are set to 10 and 50000, respectively. 50000 points are uniformly sampled from \((-2,2)^8\) as the test set, which is utilized to assess relative errors during the training process. We use the Adam optimizer with a learning rate of 0.01 for the first 1000 epochs, and 0.0001 for the subsequent 1000 epochs. The training loss and the relative errors are depicted in Figure \ref{d8_plot}, which reveals that the proposed method is in good agreement with the exact solution.

\subsection{Application to Statistical Mechanics}
We consider the 2D XY model on the lattice. On an \(L\times L\) square lattice with periodic boundary conditions, the Hamiltonian is
\[
H[\theta]=-J\sum_{\langle i,j\rangle}\cos(\theta_i-\theta_j),
\]
where \(J>0\) is the ferromagnetic exchange coupling, \(\theta_i \in[-\pi,\pi)\) is the angle of the spin at site \(i\), \(\langle i,j\rangle\) denotes nearest-neighbor pairs, and \(d=L^2\) is the total number of sites. At inverse temperature \(\beta=1/(k_B T)\), the equilibrium probability of a configuration \(\theta=(\theta_1,\dots,\theta_d)\) is given by the Boltzmann distribution
\[
p(\theta)=\frac{e^{-\beta H[\theta]}}{Z},
\]
with the partition function
\[
Z=\int_{[-\pi,\pi)^d}\prod_{i=1}^d d\theta_i\,e^{-\beta H[\theta]}.
\]

We set \(J=1\), \(L=4\) and \(\beta=0.6,0.8\).
The training set consists of 100,000 configurations drawn from the Boltzmann distribution using MCMC.
We compute the normalization factor by dividing $[-\pi,\pi)$
into 50 equal subintervals, with 40 quadrature points chosen per subinterval. 
The FTTNN consists of $d$ subnetworks, 
where each subnetwork is a fully connected network with two hidden layers of 30 neurons and utilizes the sin activation function.
For training FTTNN, we use the Adam optimizer with a learning rate of \(10^{-3}\) for 1,000 epochs. 
The energy per site is then estimated as
\begin{equation}
e
=\frac{1}{d}\int H(\theta)\,p(\theta)\,d\theta
\approx \frac{1}{M}\sum_{m=1}^{M}\frac{H(\theta^{(m)})}{d},
\end{equation}
where $\theta^{(m)}$ are samples drawn from the Boltzmann distribution \(p(\theta)\), and we set $M=1000$.
Table \ref{xy_table} compares the energy per site estimated by Born-FTT and MCMC for different values of 
$\beta$. The Born-FTT estimates are in good agreement with the MCMC reference values.
\begin{table}[htbp]
 \caption{Comparison of estimated energy per site obtained by Born-FTT and MCMC.}
    \label{xy_table}
\begin{center}
  \begin{tabular}{|c|c|c|c|} \hline
   $\beta$ & $r$ &  Born-FTT &MCMC  \\ \hline
 0.6& 4&  -0.802 & -0.79 \\ \hline
 0.8&  8& -1.117 &-1.168\\ \hline
  \end{tabular}
\end{center}
\end{table}

\section{Conclusion}\label{conclu_sec}
This work establishes Born-FTT as a continuous quantum-inspired generative model for continuous high-dimensional densities, 
breaking the discrete limitation of prior quantum-inspired generative models and removing the fixed-basis constraint of continuous TT density estimation.
Inspired by probabilistic interpretation of quantum states, 
we formulate the density by squaring a functional tensor train representation and dividing it by a normalization factor, with the TT-core functions parameterized by neural networks.
The framework combines nonnegativity, tractable normalization, direct sampling, computations of marginal distributions and provable JS divergence bounds, validated across machine learning, PDEs and statistical mechanics.
In future work, we plan to enhance Born-FTT’s expressive capability through transformations such as the wavelet transform, and to apply Born-FTT to more challenging problems, including molecular dynamics simulations.




\bibliographystyle{siamplain}
\bibliography{main}

@article{scott1979optimal,
  title={On optimal and data-based histograms},
  author={Scott, David W},
  journal={Biometrika},
  volume={66},
  number={3},
  pages={605--610},
  year={1979},
  publisher={Oxford University Press}
}

@article{oseledets2013constructive,
  title={Constructive representation of functions in low-rank tensor formats},
  author={Oseledets, Ivan V},
  journal={Constructive Approximation},
  volume={37},
  pages={1--18},
  year={2013},
  publisher={Springer}
}

@article{scott1977kernel,
  title={Kernel density estimation revisited},
  author={Scott, David W and Tapia, Richard A and Thompson, James R},
  journal={Nonlinear Analysis: Theory, Methods \& Applications},
  volume={1},
  number={4},
  pages={339--372},
  year={1977},
  publisher={Elsevier}
}

@inproceedings{kingma2013auto,
	title={Auto-{E}ncoding {V}ariational {B}ayes},
	author={Kingma, Diederik P and Welling, Max},
	booktitle={The International Conference on Learning Representations},
	year={2014}
}

@article{goodfellow2020generative,
  title={Generative adversarial networks},
  author={Goodfellow, Ian and Pouget-Abadie, Jean and Mirza, Mehdi and Xu, Bing and Warde-Farley, David and Ozair, Sherjil and Courville, Aaron and Bengio, Yoshua},
  journal={Communications of the ACM},
  volume={63},
  number={11},
  pages={139--144},
  year={2020},
  publisher={ACM New York, NY, USA}
}

@inproceedings{dinh2016density,
  title={Density estimation using real {NVP}},
  author={Dinh, Laurent and Sohl-Dickstein, Jascha and Bengio, Samy},
  booktitle={The International Conference on Learning Representations},
  year={2017}
}

@inproceedings{Dinh_2014,
	title={Nice: {N}on-linear independent components estimation},
	author={Dinh, Laurent and Kingma, Diederik P and Bengio, Samy},
	booktitle={Workshop of The International Conference on Learning Representations},
	year={2015}
}

@article{kingma2018glow,
  title={Glow: Generative flow with invertible 1x1 convolutions},
  author={Kingma, Durk P and Dhariwal, Prafulla},
  journal={Advances in neural information processing systems},
  volume={31},
  year={2018}
}

@inproceedings{grathwohl2019ffjord,
  author    = {Will Grathwohl and Ricky T. Q. Chen and Jesse Bettencourt and Ilya Sutskever and David Duvenaud},
  title     = {{FFJORD}: Free-form Continuous Dynamics for Scalable Reversible Generative Models},
  booktitle = {7th International Conference on Learning Representations ({ICLR} 2019)},
  year      = {2019},
  address   = {New Orleans, LA, USA},
  month     = may,
  publisher = {OpenReview.net},
  url       = {https://openreview.net/forum?id=rJxgknCcK7}
}

@article{leshno1993multilayer,
  title={Multilayer feedforward networks with a nonpolynomial activation function can approximate any function},
  author={Leshno, Moshe and Lin, Vladimir Ya and Pinkus, Allan and Schocken, Shimon},
  journal={Neural Networks},
  volume={6},
  number={6},
  pages={861--867},
  year={1993},
  publisher={Elsevier}
}

@article{hornik1991approximation,
  title={Approximation capabilities of multilayer feedforward networks},
  author={Hornik, Kurt},
  journal={Neural Networks},
  volume={4},
  number={2},
  pages={251--257},
  year={1991},
  publisher={Elsevier}
}

@article{ho2020denoising,
  title={Denoising diffusion probabilistic models},
  author={Ho, Jonathan and Jain, Ajay and Abbeel, Pieter},
  journal={Advances in neural information processing systems},
  volume={33},
  pages={6840--6851},
  year={2020}
}

@inproceedings{song2021denoising,
  author    = {Song, Jiaming and Meng, Chenlin and Ermon, Stefano},
  title     = {{Denoising Diffusion Implicit Models}},
  booktitle = {International Conference on Learning Representations ({ICLR})},
  year      = {2021},
  url       = {https://arxiv.org/abs/2010.02502}
}

@inproceedings{kingma2014adam,
  title={Adam: {A} method for stochastic optimization},
  author={Kingma, Diederik P and Ba, Jimmy},
  booktitle={The International Conference on Learning Representations},
  year={2015}
}

@article{lipman2022flow,
  title={Flow matching for generative modeling},
  author={Lipman, Yaron and Chen, Ricky TQ and Ben-Hamu, Heli and Nickel, Maximilian and Le, Matt},
  journal={arXiv preprint arXiv:2210.02747},
  year={2022}
}

@article{dolgov2020approximation,
  title={Approximation and sampling of multivariate probability distributions in the tensor train decomposition},
  author={Dolgov, Sergey and Anaya-Izquierdo, Karim and Fox, Colin and Scheichl, Robert},
  journal={Statistics and Computing},
  volume={30},
  number={3},
  pages={603--625},
  year={2020},
  publisher={Springer}
}

@inproceedings{novikov2021tensor,
  title={Tensor-train density estimation},
  author={Novikov, Georgii S and Panov, Maxim E and Oseledets, Ivan V},
  booktitle={Uncertainty in artificial intelligence},
  pages={1321--1331},
  year={2021},
  organization={PMLR}
}

@article{han2018unsupervised,
  title={Unsupervised generative modeling using matrix product states},
  author={Han, Zhao-Yu and Wang, Jun and Fan, Heng and Wang, Lei and Zhang, Pan},
  journal={Physical Review X},
  volume={8},
  number={3},
  pages={031012},
  year={2018},
  publisher={APS}
}

@article{oseledets2011tensor,
  title={Tensor-train decomposition},
  author={Oseledets, Ivan V},
  journal={SIAM Journal on Scientific Computing},
  volume={33},
  number={5},
  pages={2295--2317},
  year={2011},
  publisher={SIAM}
}

@article{bigoni2016spectral,
  title={Spectral tensor-train decomposition},
  author={Bigoni, Daniele and Engsig-Karup, Allan P and Marzouk, Youssef M},
  journal={SIAM Journal on Scientific Computing},
  volume={38},
  number={4},
  pages={A2405--A2439},
  year={2016},
  publisher={SIAM}
}
\end{document}